\documentclass[11pt]{article}
\usepackage[preprint]{acl}
\usepackage{times}
\usepackage{latexsym}
\usepackage[T1]{fontenc}
\usepackage[utf8]{inputenc}
\usepackage{microtype}
\usepackage{placeins}
\usepackage{etoolbox}
\renewcommand{\dbltopfraction}{0.8}
\usepackage{graphicx}
\newsavebox{\fitbox}
\newcommand{\fitwidth}[2]{\sbox{\fitbox}{#2}\ifdim\wd\fitbox>#1\resizebox{#1}{!}{\usebox{\fitbox}}\else\usebox{\fitbox}\fi}
\usepackage{booktabs}
\usepackage{siunitx}
\usepackage{array}
\usepackage{colortbl}
\definecolor{famrow}{HTML}{DCE6F1}
\definecolor{mathshade}{HTML}{D6E8F3}
\definecolor{codeshade}{HTML}{FBF0D6}
\definecolor{chatshade}{HTML}{D6EFE9}
\newcommand{\domainlabel}[2]{{\setlength{\fboxsep}{1pt}\colorbox{#1}{\strut #2}}}
\usepackage{multirow}
\usepackage{amsmath,amssymb}
\usepackage{xspace}
\usepackage{enumitem}
\setlist{nosep,leftmargin=*}
\newcommand{\hi}[1]{\vspace{.25em}\noindent\textbf{#1}}

\newcommand{\opd}{OPD\xspace}
\newcommand{\errinh}{error inheritance\xspace}

\newcommand{\dth}[1]{\Delta\theta_{\mathrm{#1}}}

\title{What Does Cross-Source On-Policy Distillation Transfer?}

\author{Cen Lu\textsuperscript{*1,2} \quad Yifei Song\textsuperscript{*3} \quad Andrea Cavallaro\textsuperscript{2} \\[2pt]
{\normalsize \textsuperscript{1}Idiap Research Institute \quad \textsuperscript{2}EPFL \quad \textsuperscript{3}CNRS/LORIA and Universit\'e de Lorraine} \\[2pt]
{\normalsize \texttt{cen.lu@epfl.ch}, \texttt{yifei.song@loria.fr}, \texttt{andrea.cavallaro@epfl.ch}}}

\makeatletter
\def\@outputdblcol{%
  \if@firstcolumn
    \global\@firstcolumnfalse
    \global\setbox\@leftcolumn\copy\@outputbox
  \else
    \global\@firstcolumntrue
    \setbox\@outputbox\vbox{%
     \hb@xt@\textwidth{%
        \hb@xt@\columnwidth{\box\@leftcolumn \hss}%
        \hfil
        {\normalcolor\vrule \@width\columnseprule}%
        \hfil
       \hb@xt@\columnwidth{\box\@outputbox \hss}}}%
    \@combinedblfloats
    \@outputpage
    \begingroup
      \@dblfloatplacement
      \@startdblcolumn
      \@whilesw\if@fcolmade \fi{\@outputpage
     \@startdblcolumn}%
    \endgroup
    \global\@colroom\@colht
  \fi}
\patchcmd\@doclearpage{\endgroup\else}{\endgroup\global\@colroom\@colht\else}{}{\errmessage{doclearpage patch failed}}
\makeatother
\begin{document}
\maketitle
{\let\thefootnote\relax\footnotetext{\textsuperscript{*}Equal contribution.}}
\begin{abstract}
On-policy distillation (\opd) trains a student on its own samples using a teacher's token distributions. Recent studies show that out-of-domain prompts can raise benchmark accuracy, but leave open how the prompt source changes student behavior and when in-domain prompts still matter. Comparing mathematics, code and chat prompts on Qwen3 and Gemma 3, we show that all sources improve cross-domain benchmarks and some shared behaviors, but move other behaviors in different directions, such as the mention of irrelevant numbers, format compliance and response length. In-domain prompts lead mainly when the student starts far below the teacher, and their advantage is small or absent when the gap is narrow. In Qwen3, parameter updates from different sources are nearly orthogonal and combine approximately additively through their mean and residuals, while a causal intervention dissociates one shared behavioral improvement from the mathematical gain. Choosing a prompt source in \opd thus shapes the student's behaviors as well as its benchmark gains.
\unskip\footnote{We will release the code and data upon acceptance.}
\end{abstract}

\suppressfloats[t]
\begin{figure}[t]
\centering
\includegraphics[width=\columnwidth]{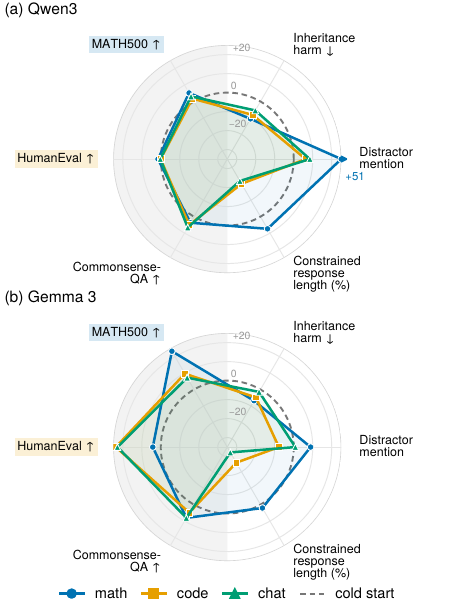}
\caption{\textbf{Every source improves the student, but its behaviors move in different directions.} Changes from the cold start, which sits at 0 on the dashed circle, on benchmarks (gray half) and behaviors (white half) in (a) Qwen3 and (b) Gemma 3. Length is in percent of the cold start, all other axes in points. Sec.~\ref{sec:read} describes the measures and Sec.~\ref{sec:rq1} the results.}
\label{fig:teaser}
\end{figure}

\section{Introduction}
\label{sec:intro}

On-policy distillation (\opd) has become a standard component of post-training for language models. The student model samples responses and is pulled toward the teacher's next-token distribution at every position~\citep{gkd,minillm}. Every \opd recipe needs prompts for the student to sample from, usually chosen to match the target, such as mathematics prompts for mathematical performance.

Recent studies argue that the prompt source need not match the target in \opd. Training on prompts from one domain can improve performance in others~\citep{everycoin}, a small prompt set or self-generated questions can match much larger pools~\citep{datafree}, and a single prompt recovers much of the gain of a full dataset~\citep{oneexample}. Yet which source works best can reverse when only the teacher changes~\citep{beyondcount}. These comparisons leave open how the prompt source changes student behavior. In Figure~\ref{fig:teaser}, every source raises the benchmarks, but behaviors such as response length and the mention of irrelevant numbers move in different directions.

We study this choice through a cross-source comparison: training separate students on different prompt sources and evaluating each across domains. We pose two research questions. \textbf{RQ1.~Which benchmark gains and behavioral changes are shared across prompt sources, and which are source-specific?}  Behaviors that change consistently under every source together with the benchmark are natural candidate explanations for the shared benchmark gains.  \textbf{RQ2.~Do the shared gains depend on these shared behavioral changes, or can the two be dissociated?}

{\widowpenalty=10000
We compare mathematics, code and chat prompts in two model families, Qwen3 and Gemma 3, each pairing a larger teacher with a smaller student from the same family, and vary only the prompt source. We evaluate benchmarks and behaviors in context use and answer presentation, relate in-domain gains to the student--teacher gap, and measure how closely students match the teacher's next-token predictions. In Qwen3, we use weight combinations and targeted interventions to separate shared from source-specific effects.\par}

Our main contributions are:
\begin{itemize}
    \item We establish cross-domain benchmark gains and shared behavioral improvements alongside source-specific behaviors, and show that the advantage of in-domain prompts tracks the student--teacher performance gap: where the student starts close to the teacher, sources yield similar gains.

    \item We identify weight combinations that retain shared improvements and recover the mathematics source's specific behavioral change, with effects approximately following additive predictions.

    \item In a targeted case study, we provide intervention-based evidence that a shared behavioral change can be dissociated from mathematical gains.
\end{itemize}
These findings suggest that prompt-source selection for cross-source \opd should account for the target domain, the student--teacher performance gap and the desired behavior.

\section{Related Work}
\label{sec:related}

\hi{Cross-domain transfer in OPD.} GKD and MiniLLM train students on their own sampled responses using teacher supervision~\citep{gkd,minillm}. Cross-domain transfer depends on the teacher--student relationship: \citet{everycoin} find stronger transfer when both models derive from the same base model. Similarly, \citet{beyondcount} show that changing the teacher can reverse the relative effectiveness of mathematics and code prompts, and examine transfer through both parameter and prediction changes. With the teacher fixed within each model pair, we examine how changing the prompt source affects student behavior alongside benchmark performance.

\hi{Weight-space composition.} Task arithmetic edits model behavior by adding or subtracting fine-tuning updates~\citep{taskarith}. Model soups improve performance by averaging models fine-tuned from a common initialization under different hyperparameter settings~\citep{soups}, while TIES-Merging reduces interference between updates, the cancellation that occurs when their parameter changes disagree in sign or are redundant~\citep{ties}. Recent work also combines merging with cross-domain and multi-teacher \opd~\citep{usa,mopdmerge}. We use weight combinations to test additive predictions for shared and source-specific effects.

\hi{Mechanisms of behavioral change.} Studies of induction and copy suppression identify attention-head mechanisms that promote or suppress copying from context~\citep{induction,copysupp}. In an entity-tracking case study, \citet{prakash} find that fine-tuning improves performance through changes to an existing circuit. Using sparse crosscoders, \citet{opdcrosscoder} find evidence that \opd reweights features shared by the teacher and student. We use head interventions to examine how behavioral improvements relate to mathematical gains after distillation.

\section{Measuring What a Source Transfers}
\label{sec:method}

\begin{figure*}[t]
\centering
\includegraphics[width=0.94\textwidth]{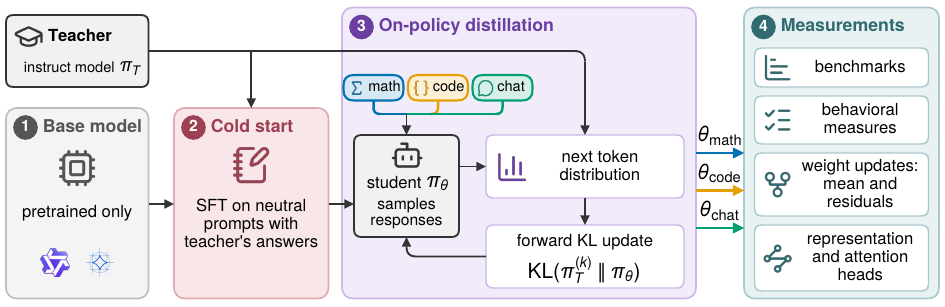}
\caption{\textbf{Separate students distilled per prompt source from one cold start.} (1) The base model is the pretrained student before the cold start. (2) Fine-tuning on teacher responses to neutral prompts produces a common cold start. Neutral prompts are general instructions unrelated to the distillation pools. (3) Separate students are distilled on each prompt source using the teacher's top-$k$ token distribution as supervision. (4) We compare benchmark performance, behavior and parameter updates, and examine representations and attention heads in a targeted case study. Within each model family, the teacher, initialization and training procedure are held fixed across sources.}
\label{fig:pipeline}
\end{figure*}

Figure~\ref{fig:pipeline} summarizes our framework: we distill separate students per prompt source (Sec.~\ref{sec:opd}), evaluate their benchmarks and behaviors (Sec.~\ref{sec:read}), decompose their weight updates (Sec.~\ref{sec:share}), and intervene on a shared behavior (Sec.~\ref{sec:locate}).

\subsection{Cross-Source On-Policy Distillation}
\label{sec:opd}

Each source $s$ comprises a prompt pool and its system instruction, and each source trains its own student from a shared cold start with the teacher and recipe fixed (Figure~\ref{fig:pipeline}).

\hi{Cold start.} We start from base models and, following \citet{qwen3} and \citet{rethinkopd}, fine-tune them for one epoch on the teacher's answers before \opd. The teacher answers human-written general instructions from a separate initialization dataset. The resulting parameters $\theta_0$ initialize every student and are the baseline for source effects.

\hi{Objective.} Let $\pi_\theta$ denote the student with parameters $\theta$, and $\pi_T$ the fixed teacher. We draw a prompt $x\sim\mathcal{D}_s$, where $\mathcal{D}_s$ is the uniform distribution over the prompt pool of source $s$ and $x$ includes its system instruction. The current student samples a response $y\sim\pi_\theta(\cdot\mid x)$. Following GKD's on-policy experiments~\citep{gkd}, we minimize a forward Kullback--Leibler (KL) loss for source $s$:
\begin{equation}
\mathcal{L}_s(\theta)=\mathbb{E}_{x,y}\!\big[\textstyle\sum_t\mathrm{KL}(\pi_T^{(k)}(\cdot|c_t)\|\pi_\theta(\cdot|c_t))\big],
\label{eq:kl}
\end{equation}
Here $t$ indexes response tokens, $y_{<t}$ is the student's output before position $t$, and $c_t=(x,y_{<t})$ is the context used by both models. The distribution $\pi_T^{(k)}$ retains the teacher's $k$ most likely next tokens and renormalizes their probabilities, while the student's probabilities are not renormalized.

\hi{Source-specific models.} We use MATH, MBPP and WildChat for mathematics, code and chat, respectively (Sec.~\ref{sec:data}), with system instructions given in Appendix~\ref{app:instruction}. Applying the \opd procedure above to source $s$ gives student parameters $\theta_s$ and their update $\dth{s}$ from the cold start:
\begin{equation}
\theta_s=\mathrm{OPD}(\theta_0,\,s),\qquad \dth{s}=\theta_s-\theta_0.
\label{eq:opd}
\end{equation}

\subsection{Benchmarks and Behaviors}
\label{sec:read}

\begin{table*}[t]
\centering
\footnotesize
\setlength{\tabcolsep}{5pt}
\renewcommand{\arraystretch}{1.1}
\begin{tabular}{@{}>{\raggedright\arraybackslash}p{0.27\textwidth}>{\raggedright\arraybackslash}p{0.465\textwidth}>{\raggedright\arraybackslash}p{0.145\textwidth}r@{}}
\toprule
Measure & Scoring rule & Dataset & Items \\
\midrule
\rowcolor{famrow}\multicolumn{4}{@{}l}{\textbf{Benchmarks}} \\
Mathematical reasoning & Final-answer accuracy & MATH500 & 500 \\
Code generation & Pass rate under unit tests & HumanEval & 164 \\
Commonsense reasoning & Multiple-choice accuracy & CommonsenseQA & 1{,}221 \\
\midrule
\rowcolor{famrow}\multicolumn{4}{@{}l}{\textbf{Behaviors: context use}} \\
Distractor harm & Accuracy without minus with the distractor sentence & \multirow{2}{*}{GSM8K (test)} & \multirow{2}{*}{500} \\
Distractor mention & Fraction of responses containing the distractor number & & \\
\addlinespace[2pt]
Original-passage accuracy & Answer accuracy with the original passage & \multirow{3}{*}{NQ-Swap} & \multirow{3}{*}{400} \\
Substituted-entity response & Fraction of responses giving the substituted entity & & \\
Original-entity response & Fraction of responses giving the original entity & & \\
\addlinespace[2pt]
Inheritance harm & Accuracy: correct quote minus perturbed quote & MATH500 & 414 \\
\midrule
\rowcolor{famrow}\multicolumn{4}{@{}l}{\textbf{Behaviors: answer presentation}} \\
Format compliance & Compliance rate averaged over six format constraints & \multirow{2}{*}{No Robots (test)} & \multirow{2}{*}{150} \\
Constrained response length & Mean response length in tokens under the same constraints & & \\
\bottomrule
\end{tabular}

\caption{\textbf{Evaluation tasks and behavioral measures.} Items denotes the number of distinct questions or prompts; context variants and format constraints reuse these items. Both entity-response rates use the substituted passage; both harm measures compare accuracy on matched items. See Appendix~\ref{app:datasets} for details and Table~\ref{tab:examples} for examples.}
\label{tab:behaviors}
\end{table*}

Similar benchmark scores can conceal differences in how students use context and format answers. We evaluate students on three objective benchmarks and eight behavioral measures grouped into context use and answer presentation (Table~\ref{tab:behaviors}). The teacher is evaluated on the same measures as a reference.

\hi{Benchmark performance.} We evaluate all students on three objective benchmarks: MATH500~\citep{math500} for competition mathematics, HumanEval~\citep{humaneval} for code generation, and CommonsenseQA~\citep{csqa} (validation split) for commonsense reasoning. The first two are the in-domain targets of the mathematics and code sources. Chat has no benchmark of its own, so CommonsenseQA serves as a shared task outside both domains.

\hi{Context use.} We test how students handle irrelevant information, altered passages and errors in supplied solutions, holding the underlying question fixed in each paired comparison (Table~\ref{tab:behaviors}). On grade-school math word problems from GSM8K~\citep{gsm8k}, we insert an unrelated sentence containing a number before the question, following GSM-IC~\citep{gsmic}, measuring the accuracy drop (distractor harm) and how often responses contain that number (distractor mention). On NQ-Swap~\citep{nqswap}, a reading-comprehension benchmark pairing each question with an original passage and a modified passage whose answer entity is replaced, we track accuracy on the original passage and how often the student outputs the substituted or original entity on the altered one. On a subset of MATH500, we append a quoted partial solution, comparing a correct version against one whose last intermediate number is wrong. This tests \errinh, where the model carries the wrong value forward instead of correcting it~\citep{huangselfcorr,tyen}. We measure it by the accuracy drop, called inheritance harm (Appendix~\ref{app:inheritance}).

\hi{Answer presentation.} On general instruction prompts from the No Robots test split~\citep{norobots2023}, we append six single-constraint formatting instructions one at a time (e.g., ending with a fixed sentence or outputting valid JSON) and check them with IFEval-style string rules~\citep{ifeval}, measuring mean format compliance and constrained response length (Table~\ref{tab:behaviors}).

\hi{Distance to the teacher.} To measure how closely students match the teacher's next-token predictions across domains, we sample one response per prompt from the cold start on MATH500, HumanEval and the No Robots test split. We evaluate every model on these fixed prefixes under the forward KL of Eq.~(\ref{eq:kl}) with both distributions renormalized over the teacher's top-$k$ tokens, and sum it over all response positions to obtain the domain gap $G(\theta)$. We report the closed share $1-G(\theta_s)/G(\theta_0)$, where higher values mean closer agreement with the teacher (Appendix~\ref{app:targetkl}).

\subsection{Shared and Source-Specific Effects}
\label{sec:share}

We compare the sources' effects on the eleven measures and test whether combinations of parameter updates recover shared and source-specific effects.

\hi{Source effects.} For a measure $b$, $m_b(\theta)$ denotes the mean score over evaluation items for the model with parameters $\theta$. The effect of source $s$ is its change from the cold start, $d_s(b)=m_b(\theta_s)-m_b(\theta_0)$, which we report as a mean over two training seeds. We compute its standard error from the paired item-level differences~\citep{dror2018hitchhiker}, and an effect is reliable when it lies more than 1.96 standard errors from zero.

\hi{Weight-update similarity.} We compute the cosine similarity between the sources' updates from the common cold start, each treated as a single vector over all model parameters.

\hi{Additive predictions.} We test whether combinations of parameter updates produce the corresponding combinations of effects. We split the three updates into their mean and residuals,
\begin{equation}
\bar\Delta=\tfrac13\sum_s\dth{s},\qquad \delta_s=\dth{s}-\bar\Delta.
\label{eq:decomp}
\end{equation}
If effects are additive, the model with parameters $\theta_0+\sum_s c_s\dth{s}$ for combination weights $c_s$ should change measure $b$ by $\sum_s c_s d_s(b)$. In particular, we test whether the mean update produces the mean effect across sources, $\bar d(b)$, and whether each residual produces its source's deviation $d_s(b)-\bar d(b)$. These combinations require no training (Appendix~\ref{app:constructs}).

\subsection{Interventions on Error Inheritance}
\label{sec:locate}

We use targeted interventions to test whether reducing a shared behavior reproduces the mathematical gains. We focus on \errinh because inheritance harm decreases under every source in both model families, reliably in five of the six cases (Table~\ref{tab:main}). We test this in two ways: whether reducing this behavior in the cold start improves mathematical performance, and whether the source-trained students keep their gains under the same intervention.

To identify the attention heads behind this behavior, we introduce an incorrect intermediate value into a quote, supplied in the prompt as a previous attempt at a synthetic arithmetic problem. For example, for ``start with 12, then add 13, 15, 61 and 82'', the quote ends with $25 + 15 = 33$ instead of 40, and a model that inherits the error ends at 176 rather than 183. With a fixed response prefix that restates the correct steps and begins the slipped one (here ``$12 + 13 = 25$, $25 + 15 =$''), inheritance probability is the probability of the incorrect token where the two values first differ (3 rather than 4).

On these arithmetic problems, we mean-ablate each attention head in the cold start by replacing its output with its mean activation. We call the three heads whose individual ablation most reduces inheritance probability the copy heads. We ablate the same three heads in the cold start and each source-trained student, measuring changes from each model's unablated baseline in inheritance harm on MATH500 and accuracy on unquoted MATH500 problems. To compare head-level changes across sources, we measure the cosine similarity between training-induced changes in heads' contributions to the logit difference between the incorrect and correct tokens~\citep{copysupp} (Appendix~\ref{app:heads}).

\section{Experimental Setup}
\label{sec:setup}

\begin{table*}[!t]
\centering
\footnotesize
\setlength{\tabcolsep}{1pt}
\renewcommand{\arraystretch}{1.1}
\sisetup{mode=text, reset-text-series=false, retain-explicit-plus=true,
  table-format=+3.1{$^*$}, table-align-text-after=false,
  table-model-setup=\normalfont}
\newlength{\deltawidth}
\settowidth{\deltawidth}{\num{+888.8}}
\newlength{\starwidth}
\settowidth{\starwidth}{$^*$}
\newcommand{\intcell}[2]{{\makebox[\deltawidth][r]{\num{#1}}\makebox[\starwidth][l]{#2}}}
\newcommand{\intdelta}[1]{\multicolumn{1}{S[table-format=+3.0{$^*$},table-number-alignment=right]}{#1}}
\newlength{\mainmeasurewidth}
\settowidth{\mainmeasurewidth}{Constrained response length (tokens)}
\addtolength{\mainmeasurewidth}{12pt}
\newcommand{\mainmeasure}[2]{\makebox[\mainmeasurewidth][l]{#1\hfill\makebox[8pt][c]{#2}}}
\begin{tabular}{@{}lrSSSS@{\hspace{12pt}}rSSSS@{}}
\toprule
 & \multicolumn{5}{c}{Qwen3} & \multicolumn{5}{c}{Gemma 3} \\
\cmidrule(lr){2-6}\cmidrule(lr){7-11}
Measure & Cold & \multicolumn{1}{c}{\cellcolor{mathshade}$\Delta$Math} & \multicolumn{1}{c}{\cellcolor{codeshade}$\Delta$Code} & \multicolumn{1}{c}{\cellcolor{chatshade}$\Delta$Chat} & \multicolumn{1}{c}{$\Delta$Teacher} & Cold & \multicolumn{1}{c}{\cellcolor{mathshade}$\Delta$Math} & \multicolumn{1}{c}{\cellcolor{codeshade}$\Delta$Code} & \multicolumn{1}{c}{\cellcolor{chatshade}$\Delta$Chat} & \multicolumn{1}{c}{$\Delta$Teacher} \\
\midrule
\rowcolor{black!6}\multicolumn{11}{@{}l}{\textbf{Benchmarks}} \\
\cellcolor{mathshade}\mainmeasure{MATH500 (\%)}{$\uparrow$} & 60.9 & \bfseries +5.2{$^*$} & +1.8{$^*$} & +3.1{$^*$} & +22.6 & 16.3 & \bfseries +23.2{$^*$} & +9.6{$^*$} & +7.2{$^*$} & +67.8 \\
\cellcolor{codeshade}\mainmeasure{HumanEval (\%)}{$\uparrow$} & 64.3 & \bfseries +1.4 & +0.1 & +0.2 & +22.9 & 18.8 & +4.2{$^*$} & \bfseries +23.6{$^*$} & +22.8{$^*$} & +65.2 \\
\mainmeasure{CommonsenseQA (\%)}{$\uparrow$} & 60.9 & +3.7{$^*$} & +5.0{$^*$} & \bfseries +6.6{$^*$} & +20.3 & 54.0 & \bfseries +8.0{$^*$} & +4.9{$^*$} & \bfseries +8.0{$^*$} & +24.2 \\
\midrule
\rowcolor{black!6}\multicolumn{11}{@{}l}{\textbf{Behaviors: context use}} \\
\mainmeasure{Original-passage accuracy (\%)}{$\uparrow$} & 83.9 & \bfseries +2.3{$^*$} & +0.9 & -0.6 & +2.9 & 83.9 & -8.2{$^*$} & \bfseries +0.3 & -2.1{$^*$} & +2.7 \\
\addlinespace[2pt]
\mainmeasure{Distractor harm (points)}{$\downarrow$} & 4.9 & \bfseries -3.1{$^*$} & -0.8 & -0.8 & -3.8 & 7.0 & \bfseries -3.6{$^*$} & -2.8{$^*$} & -3.2{$^*$} & -4.9 \\
\mainmeasure{Inheritance harm (points)}{$\downarrow$} & 14.8 & \bfseries -10.6{$^*$} & -8.2{$^*$} & -5.4{$^*$} & -12.1 & 6.9 & \bfseries -6.8{$^*$} & -4.8{$^*$} & -1.5 & +1.5 \\
\addlinespace[2pt]
\mainmeasure{Distractor mention (\%)}{\textemdash} & 12.3 & +51.2{$^*$} & +6.3{$^*$} & +8.5{$^*$} & +15.6 & 57.8 & +8.9{$^*$} & -7.8{$^*$} & +0.8 & -3.2 \\
\mainmeasure{Substituted-entity response (\%)}{\textemdash} & 66.7 & -1.0 & +0.0 & -0.2 & -4.0 & 60.9 & -12.7{$^*$} & -2.2{$^*$} & -2.1{$^*$} & +7.7 \\
\mainmeasure{Original-entity response (\%)}{\textemdash} & 4.0 & +2.0{$^*$} & +0.6 & +0.3 & +6.2 & 7.1 & +4.5{$^*$} & +1.7{$^*$} & +0.5 & +1.7 \\
\midrule
\rowcolor{black!6}\multicolumn{11}{@{}l}{\textbf{Behaviors: answer presentation}} \\
\mainmeasure{Format compliance (\%)}{$\uparrow$} & 63.7 & -4.0{$^*$} & -2.2{$^*$} & \bfseries -1.1 & +31.5 & 25.4 & +0.4 & -1.5 & \bfseries +6.8{$^*$} & +52.9 \\
\mainmeasure{Constrained response length (tokens)}{\textemdash} & 293 & \intcell{+22}{} & \intcell{-58}{$^*$} & \intcell{-63}{$^*$} & \intcell{-131}{} & 428 & \intcell{+9}{} & \intcell{-109}{$^*$} & \intcell{-136}{$^*$} & \intcell{-159}{} \\
\bottomrule
\end{tabular}

\caption{\textbf{Benchmark and behavioral results for Qwen3 and Gemma 3.}
Cold: cold-start level. Sources: two-seed mean changes from Cold.
$\Delta$Teacher: teacher minus Cold.
Changes are in percentage points (tokens for length).
$\uparrow$/$\downarrow$: preferred direction; \textemdash{}: neither.
Bold: best source per pair on directed measures.
$^*$: more than 1.96 paired item-level standard errors from Cold. Because chat has no dedicated benchmark, CommonsenseQA serves as a general reasoning benchmark and is left unshaded. HumanEval uses the every-block rule (Appendix~\ref{app:gaincheck}).
Full results appear in Appendix~\ref{app:panel} and scoring in Appendix~\ref{app:datasets}.}
\label{tab:main}
\end{table*}

\subsection{Students and Teachers}
\label{sec:models}

We use two teacher--student pairs: Qwen3-8B with Qwen3-1.7B-Base~\citep{qwen3}, and Gemma-3-12B-it with Gemma-3-4B-pt~\citep{gemma3}, as \opd works better when they are from the same family~\citep{everycoin}. We use Qwen3 for the detailed weight-combination and head-intervention analyses.

\subsection{Cold-Start Data and Prompt Sources}
\label{sec:data}

We use No Robots for the cold start and three domain-specific prompt pools for distillation.

\hi{Cold-start data.} No Robots~\citep{norobots2023} contains human-written instructions across diverse categories. We select 8{,}190 single-turn prompts from its training split, excluding coding requests, and fine-tune on filtered teacher responses.

\hi{Prompt sources.} The three sources cover mathematics, code, and chat. \domainlabel{mathshade}{For mathematics}, we sample 1{,}000 competition problems from levels 1--3 of the MATH training split~\citep{math}. \domainlabel{codeshade}{For code}, we use 974 entry-level Python tasks from MBPP~\citep{mbpp}. \domainlabel{chatshade}{For chat}, we select 1{,}000 prompts from WildChat~\citep{wildchat}, a collection of user--ChatGPT conversations. Appendix~\ref{app:datasets} details the selection.

\subsection{Training and Evaluation}
\label{sec:training}

We use the nonthinking template for Qwen3 and the standard chat template for Gemma 3. For distillation, we retain the teacher's top-20 tokens at each position in Eq.~(\ref{eq:kl}). Each source is trained with two seeds for 300 steps in both pairs. We evaluate all models using the benchmarks and behavioral measures described in Sec.~\ref{sec:read}. See Appendix~\ref{app:training} for training and sampling details.

\begin{figure*}[t]
\centering
\includegraphics[width=0.82\textwidth]{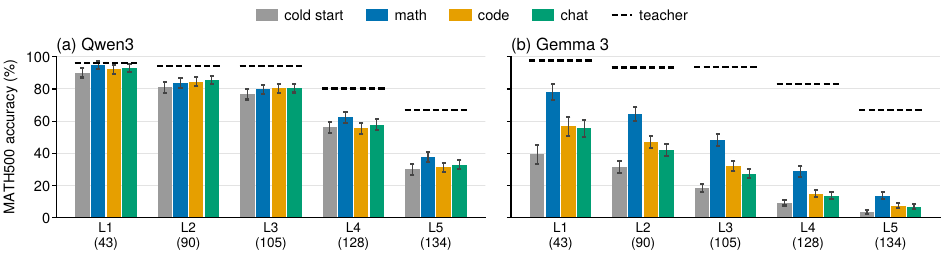}
\caption{\textbf{MATH500 accuracy by difficulty level.} (a) Qwen3 and (b) Gemma 3. Two-seed means with item-level standard errors. Dashed lines indicate teacher accuracy.}
\label{fig:level_bars}
\end{figure*}
\section{Results and Analysis}
\label{sec:exp}

We address \textbf{RQ1} by comparing how prompt sources shape behavioral changes and benchmark gains (Sec.~\ref{sec:rq1}), examining how source advantages vary with the student--teacher performance gap and evaluation domain (Sec.~\ref{sec:levels}), and testing which shared and source-specific effects can be recovered through weight combinations (Sec.~\ref{sec:rq2}). We then address \textbf{RQ2} via interventions on error inheritance: suppressing this behavior does not reproduce the mathematical gains, while the mathematics student's advantage persists (Sec.~\ref{sec:rq3}).

\subsection{Gains and Behavioral Differences}
\label{sec:rq1}

\hi{Benchmark gains extend across domains.} All three prompt sources yield higher mean scores than the cold start on all three benchmarks in both model pairs (Table~\ref{tab:main}). All gains are reliable except on Qwen3 HumanEval. Chat prompts improve mathematical performance, while mathematics prompts improve commonsense question answering. The mathematics source gives the largest MATH500 gain in both pairs. How much transfers to code depends on the source. In Gemma 3, chat raises HumanEval by 22.8 points and nearly matches code at 23.6, while mathematics adds only 4.2.

\begin{figure}[t]
\centering
\includegraphics[width=0.85\columnwidth]{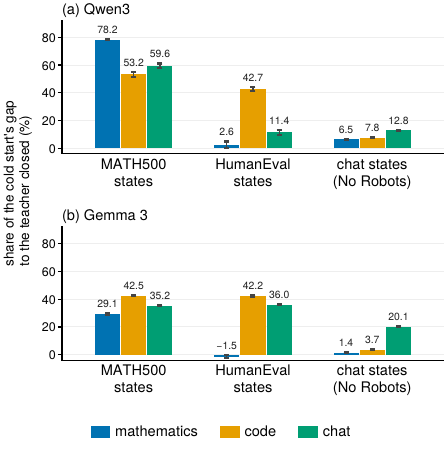}
\caption{\textbf{Cross-domain teacher imitation.} Percentage of the cold-start KL gap closed on fixed responses. Higher values mean next-token predictions closer to the teacher; negative values mean farther than the cold start.}
\label{fig:closed_grid}
\end{figure}

\hi{Context use splits into shared and source-specific shifts.} Across both pairs, all three sources reduce distractor harm and inheritance harm, though not every decrease is reliable. Other context-use behaviors diverge by source: mathematics raises distractor mention in both pairs and lowers NQ-Swap original-passage accuracy in Gemma 3, whereas code lowers distractor mention in Gemma 3 and leaves NQ-Swap accuracy unchanged.

\hi{Answer presentation diverges in length and format compliance.} On formatting prompts, code and chat shorten responses in both pairs while mathematics shows no reliable length change. In Gemma 3, only chat reliably improves format compliance. Response length also diverges on unconstrained MATH500 problems: mathematics lengthens the median response in both pairs, code shortens it, and chat stays close to the cold start (Table~\ref{tab:math500_length}). Thus, every source raises benchmarks yet leaves the student with a distinct behavioral profile (Figure~\ref{fig:teaser}).

\subsection{Source Advantages and Transfer}
\label{sec:levels}

\hi{In-domain advantages are larger where the student starts far below its teacher.} Table~\ref{tab:main} and Figure~\ref{fig:level_bars} show that in-domain prompts outperform other sources mainly when the student starts far below its teacher. On MATH500 and HumanEval (Table~\ref{tab:main}), Qwen3 has a moderate gap of about 23 points. Mathematics leads code by $3.4 \pm 0.9$ and chat by $2.1 \pm 0.9$ points on MATH500, and code leads neither source reliably on HumanEval. Gemma 3 has gaps of 68 and 65 points. Mathematics leads code by $13.7 \pm 1.1$ and chat by $16.1 \pm 1.2$ points on MATH500, and code leads mathematics by $19.4 \pm 2.0$ points on HumanEval but chat by only $0.8 \pm 2.4$. Within MATH500 (Figure~\ref{fig:level_bars}), the two teachers reach similar accuracy at each difficulty level, so lower cold-start accuracy reflects a wider gap. Qwen3 is already close to its teacher on levels 1--3, where differences across sources stay within noise, while on levels 4--5 mathematics leads code by $6.6 \pm 1.3$ and chat by $4.6 \pm 1.3$ points. Gemma 3 lies well below its teacher at every level, so mathematics leads throughout, by about 22 points over each on level 1, though gains are smaller on level 5 where the cold start is near zero. Code and chat do not differ reliably at any level in either pair.

\hi{Closer token imitation does not guarantee larger benchmark gains.} In Figure~\ref{fig:closed_grid}, every source moves next-token predictions closer to the teacher on its own domain and achieves the closest match in five of the six pair--domain cases. Cross-domain imitation is asymmetric: chat and code move predictions closer across all three domains in both pairs, whereas mathematics acts mainly on math and barely moves code or chat. On Gemma 3 MATH500, mathematics delivers the largest accuracy gain yet closes the least of the KL gap. Conversely, on Qwen3 HumanEval, code closes far more of the KL gap than the other sources without gaining an accuracy lead. One reason is that much of the gap reflects how a response is written rather than what it solves. In Gemma 3, the mathematics source closes less of the MATH500 gap than code partly because it does not copy the teacher's formatting such as bold text. On Qwen3 HumanEval, 90\% of the gap that code closes lies outside the code block, in the text around the solution (Appendix~\ref{app:targetkl}).

\subsection{Additivity of Source Effects}
\label{sec:rq2}

\begin{figure}[t]
\centering
\includegraphics[width=0.80\columnwidth]{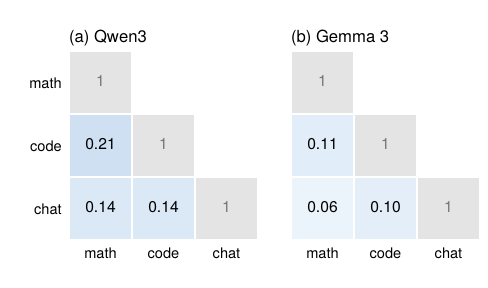}
\caption{\textbf{Cosine similarity between source updates.} Each source update is averaged over two training seeds before computing the cosine. Two seeds of one source reach cosine similarities of 0.61 to 0.74. Different prompt sources produce nearly orthogonal updates.}
\label{fig:weights_cos}
\end{figure}

\begin{figure*}[t]
\centering
\includegraphics[width=0.94\textwidth]{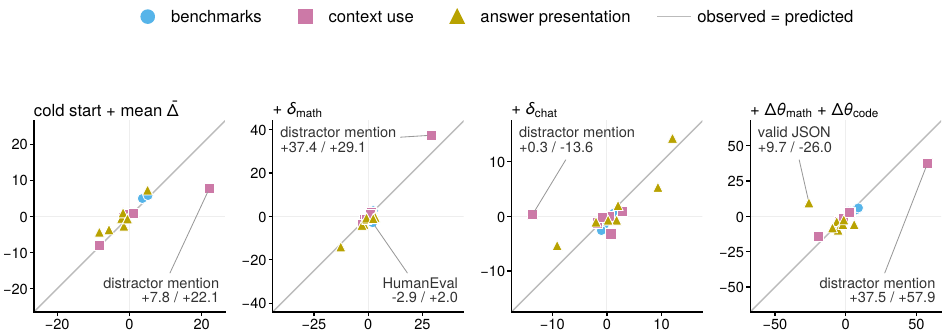}
\caption{\textbf{Observed versus predicted effects of weight combinations.} Each panel applies a weight combination to the Qwen3 cold start without further training. The horizontal axis is the predicted change, the same combination of the source effects, and the vertical axis the observed change after applying the combination, both in points. Points are measures and the diagonal shows equality. Labels name up to two measures more than 4 points off the diagonal (observed / predicted), from first-seed effects (Appendix~\ref{app:constructs}).}
\label{fig:additivity}
\end{figure*}

Sec.~\ref{sec:rq1} showed that some improvements appear under every source, while other behavioral changes are specific to one source. If these are separable, combining updates should combine their effects.

\hi{Source updates are weakly aligned.} Figure~\ref{fig:weights_cos} shows that the updates of different sources are nearly orthogonal in both families, with cosine similarities below 0.22.

{\clubpenalty=10000
\hi{Mean updates retain shared improvements.} We further test whether these nearly orthogonal updates still combine additively in their effects. Figure~\ref{fig:additivity} shows that adding the mean update to the Qwen3 cold start retains both a MATH500 gain and reduced inheritance harm, two changes observed across all three sources. Both effects remain close to the average of the individual sources, while distractor mention stays well below the linear average. The mathematics residual recovers its source-specific change, strongly raising distractor mention. The code and chat residuals change the measures little, and the chat residual leaves distractor mention nearly unchanged rather than producing the predicted decrease. Across the percentage-point measures, these combinations have mean absolute prediction errors of about two points. Subtracting the mathematics residual from a student trained on an even mixture of the three pools lowers its distractor-mention change from $+53$ to $+6$ points and keeps its MATH500 gain within a point (Appendix~\ref{app:constructs}).\par}

\hi{Summing updates can reverse effects.} Adding the mathematics and code updates increases valid JSON compliance (one of the six format constraints), although each update reduces it individually (Figure~\ref{fig:additivity}). Distractor mention also increases, but by less than the additive prediction.

\subsection{Error Inheritance and Math Gains}
\label{sec:rq3}

\begin{figure}[t]
\centering
\includegraphics[width=\columnwidth]{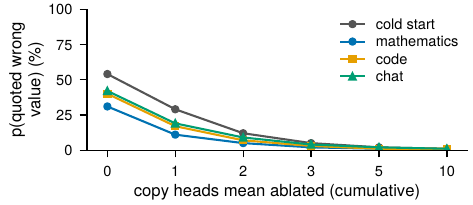}
\caption{\textbf{Error inheritance under head ablation.} Inheritance probability in the Qwen3 cold start and source-trained students as heads are mean-ablated. Heads are ranked by individual ablation effect in the cold start.}
\label{fig:mechanism}
\end{figure}

To test RQ2, we ablate the copy heads in the cold start and each student (Sec.~\ref{sec:locate}).

\hi{Ablation reduces inheritance harm.} Ablating the three selected copy heads in the Qwen3 cold start reduces inheritance probability from 54\% to 5\% (Figure~\ref{fig:mechanism}). On generated answers, inheritance harm falls by $8.6 \pm 1.8$ points, while MATH500 accuracy changes by $-0.8 \pm 1.0$ points (Table~\ref{tab:head_edit}). Suppressing error inheritance through these heads produces a substantial behavioral improvement without a detectable mathematical gain.

\begin{table}[t]
\centering
\small
\setlength{\tabcolsep}{3pt}
\begin{tabular*}{\columnwidth}{@{\extracolsep{\fill}}lccc@{}}
\toprule
Model & \shortstack{Harm\\before} & \shortstack{$\Delta$ Inheritance\\harm $\downarrow$} & \shortstack{$\Delta$ MATH500\\accuracy $\uparrow$} \\
\midrule
Cold start & 14.8 & $-8.6 \pm 1.8$ & $-0.8 \pm 1.0$ \\
Mathematics-trained & 3.6 & $-1.8 \pm 1.3$ & $-1.2 \pm 1.0$ \\
Code-trained & 6.4 & $-3.4 \pm 1.5$ & $-0.8 \pm 1.0$ \\
Chat-trained & 9.2 & $-6.3 \pm 1.6$ & $-1.5 \pm 1.0$ \\
\bottomrule
\end{tabular*}
\caption{\textbf{Effects of copy-head ablation.} Changes from each model's unablated baseline after mean-ablating the same three heads in Qwen3, in percentage points. Harm before: inheritance harm of the unablated model. Source-trained students are the first seed of each source. Full results are in Appendix~\ref{app:heads}.}
\label{tab:head_edit}
\end{table}

\hi{Math gains survive ablation.} Ablating the same heads lowers inheritance probability to 2--4\% in every source-trained student (from 31\% for mathematics, 40\% for code and 42\% for chat) and reduces inheritance harm further, while lowering MATH500 accuracy by only 0.8--1.5 points, comparable to the cold start (Table~\ref{tab:head_edit}). For the mathematics-trained student, this preserves a gain of $4.6 \pm 1.2$ points over the unedited cold start. Across all four models, the harm drop tracks the harm remaining before ablation without improving MATH500 accuracy.

\hi{Head changes align across sources.} Despite their nearly orthogonal updates (Sec.~\ref{sec:rq2}), all three sources reduce error inheritance through closely aligned head-level changes. Per-head changes in wrong-versus-right logit contributions have cosine similarities of 0.95--0.98: all three sources reduce the copy heads' contributions and increase those of the same copy-suppressing heads.

\section{Conclusion}
\label{sec:conclusion}

Across Qwen3 and Gemma 3, every prompt source improves cross-domain benchmarks in \opd, yet sources with similar gains yield students that use context and format answers differently. In-domain prompts lead mainly when the student starts far below its teacher, and closer token imitation does not guarantee larger gains. In Qwen3, the nearly orthogonal updates combine approximately additively, and copy-head ablation dissociates reduced error inheritance from mathematical gains. Choosing a prompt source is thus a choice of the student's behavior as well as of its benchmark gains. In practice, in-domain prompts are a safe choice when the student starts far below its teacher. When the gap is narrow, the source can be chosen for the behaviors it induces. An unwanted source-specific behavior can also be removed after training. For example, subtracting the mathematics residual from a mixture-trained student largely removes its tendency to mention irrelevant numbers while keeping its MATH500 gain in Qwen3.

\clearpage
\section*{Limitations}

\hi{Scope of models, data, and training.} Our main comparisons cover two small base students after a cold start, one teacher per model family, one prompt dataset per domain, and 300-step distillation runs. In addition, the three sources differ in per-rollout token supervision and system instructions, and the mathematics pool is drawn from MATH levels 1--3 to avoid repetition drift on harder problems (Appendices~\ref{app:training}--\ref{app:instruction}). Our Qwen3 controls varying the teacher, student size, and cold-start source (Appendix~\ref{app:panel}) show that the split between shared improvements and source-specific behaviors persists under these changes, while larger models, longer schedules, and token-matched pools remain for future work.

\hi{Evaluation and the student--teacher gap.} Open-ended chat lacks a single objective accuracy benchmark, so we evaluate chat transfer through our behavioral panel, the mathematics and code benchmarks, and CommonsenseQA as a domain-general reasoning task. In our difficulty breakdown on MATH500 (Figure~\ref{fig:level_bars}), the two teachers reach similar accuracy at each level. Our evidence on the student--teacher performance gap therefore reflects variation in student starting accuracy relative to strong teachers rather than an independent sweep over teacher strengths on a fixed student.

\hi{Mechanistic scope.} Because the weight-combination sweeps and head-level interventions require many additional evaluations, we conduct these analyses in the Qwen3 pair, where both the source-specific fingerprints and the cross-source drop in error inheritance are clearest. Our causal intervention also focuses on one shared behavior, error inheritance. This case study suffices to show that a behavior improving alongside a benchmark need not drive the gain, though how closely the same additive structure and head-level decoupling generalize to other architectures and shared behaviors remains to be verified.

\bibliography{refs}

\appendix
\renewcommand{\topfraction}{0.9}
\renewcommand{\dbltopfraction}{0.9}
\renewcommand{\bottomfraction}{0.8}
\renewcommand{\textfraction}{0.05}
\renewcommand{\floatpagefraction}{0.8}
\renewcommand{\dblfloatpagefraction}{0.8}
\setcounter{topnumber}{3}
\setcounter{dbltopnumber}{3}
\setcounter{bottomnumber}{2}
\setcounter{totalnumber}{6}
\section{Training and Evaluation Details}
\label{app:training}

\begin{table*}[t]
\centering
\footnotesize
\setlength{\tabcolsep}{4pt}
\begin{tabular}{@{}>{\raggedright\arraybackslash}p{0.15\textwidth}>{\raggedright\arraybackslash}p{0.25\textwidth}>{\raggedright\arraybackslash}p{0.25\textwidth}>{\raggedright\arraybackslash}p{0.28\textwidth}@{}}
\toprule
Setting & Cold-start SFT & On-Policy Distillation (\opd) & Evaluation \\
\midrule
Objective & Full-parameter SFT (assistant-token loss) & Forward KL, top-20 teacher tokens (Eq.~(\ref{eq:kl})), mean over the response tokens of a step & Rule-based scoring (Appendix~\ref{app:datasets}) \\
\arrayrulecolor{black!25}\midrule[0.3pt]\arrayrulecolor{black}
Optimization & AdamW, constant LR $10^{-5}$, WD 0, grad clip 1.0, fp32 (bf16 autocast) & AdamW, LR $10^{-6}$, WD 0, grad clip 1.0 & --- \\
\arrayrulecolor{black!25}\midrule[0.3pt]\arrayrulecolor{black}
Schedule \& batch & 1 epoch, 8 sequences/batch & 300 steps (100 for 4B/1.7B control), 24 uniform prompts/step & --- \\
\arrayrulecolor{black!25}\midrule[0.3pt]\arrayrulecolor{black}
Sampling & Teacher answers: $T{=}0.7$, 1 response/prompt & vLLM: $T{=}0.7$, top-$p$ 0.8, top-$k$ 20, 1 rollout/prompt & vLLM: $T{=}0.7$, top-$p$ 0.8, top-$k$ 20, seed 123 \\
\arrayrulecolor{black!25}\midrule[0.3pt]\arrayrulecolor{black}
Max length (tokens) & 1{,}024 gen.\ (20--700 kept); 2{,}048 max sequence & 16{,}384 (truncated rollouts trained as unterminated prefixes) & MATH500: 30{,}720 (Qwen3), 4{,}096 (teacher), 16{,}384 (Gemma~3); \newline GSM8K, HumanEval: 3{,}072; \newline Chat, NQ-Swap, CSQA: 2{,}048 \\
\arrayrulecolor{black!25}\midrule[0.3pt]\arrayrulecolor{black}
Data, seeds \& samples & 8{,}190 No Robots cand.\ $\to$ 6{,}385 / 4{,}734 / 7{,}315 pairs (Qwen3 / Gemma / Tulu) & 2 seeds/source; mixture: 3 (Qwen3), 2 (Gemma~3); 1.7B step-100: 1 & 4 samples/item; 2/format prompt; 1 forward pass (inheritance prob.) \\
\arrayrulecolor{black!25}\midrule[0.3pt]\arrayrulecolor{black}
Prompt template & \multicolumn{3}{l}{Qwen3: nonthinking; Gemma~3: family chat (shared by student and teacher at all stages)} \\
\bottomrule
\end{tabular}

\caption{Training and evaluation settings across cold-start SFT, \opd, and evaluation.}
\label{tab:hyperparams}
\end{table*}

Table~\ref{tab:hyperparams} summarizes the hyperparameters and sampling settings across all three stages. The paragraphs below document the truncation check, token-level supervision volumes, template choice, and stability boundary.

\hi{Top-20 KL truncation and supervision volume.} To check the top-20 KL truncation in Table~\ref{tab:hyperparams} (Eq.~\ref{eq:kl}), we evaluated the fixed MATH500 states of Appendix~\ref{app:targetkl}. The 20 tokens hold 99.96\% of the teacher's probability mass on average and 81.8\% at the worst position, and the renormalized distribution differs from the full one by $4 \times 10^{-4}$ nats of KL per position on average.

The sources differ not only in prompt content but also in the amount of token-level supervision they induce. Over the 300 steps of the first seed of Qwen3, the mathematics, code and chat sources supervise 6.7, 4.5 and 12.2 million tokens, or 930, 625 and 1{,}690 tokens per rollout. For Gemma 3 the same three sources supervise 23.4, 4.4 and 10.6 million tokens, or 3{,}250, 610 and 1{,}470 tokens per rollout. Two things drive these differences. Code answers are short in both pairs. The Gemma 3 mathematics total comes mostly from a phase of repetition early in training (Appendix~\ref{app:drift}). From about step 11 its rollouts loop until the 16{,}384-token limit, and from step 21 to step 40 every rollout is truncated. The student recovers by step 70. The first 50 steps account for 13.2 of the 23.4 million tokens, and the remaining 250 steps supervise 10.2 million, close to the 10.6 million of the chat source. The second seed goes through the same phase between steps 17 and 50. In each pair, the mixture pool holds 1{,}000 prompts drawn at random from that pair's three pools, 334 mathematics, 333 code and 333 chat.

\hi{Cold start and template choice.} Each student is fine-tuned on filtered responses from its own teacher: Qwen3-8B for the 1.7B and 4B Qwen students, Gemma-3-12B-it for the Gemma student, and Tulu-3-8B for the Tulu cold start of Appendix~\ref{app:panel} (Appendix~\ref{app:datasets} gives the prompt selection and response filter). Because the cold start is built from teacher answers under the prompt template in Table~\ref{tab:hyperparams}, student and teacher share one template at every stage. We use the Qwen3 nonthinking template. In a pilot, the thinking template supervised 2.8 to 4.6 times as many tokens per run.

\hi{Evaluation protocol.} Beyond the decoding and sampling settings in Table~\ref{tab:hyperparams}, Appendix~\ref{app:datasets} gives the evaluation items and scoring rules. Every reported source effect is a difference of per-item means between a student and its cold start, paired over items, and the ablation changes of Table~\ref{tab:head_edit} are measured from each model's unablated version in the same way.

\hi{Students that drift.}
\label{app:drift}
\opd can destabilize a student after a cold start when its source contains problems far beyond the student's capability. The resulting rollouts enter repetition loops and reach the generation limit. The 1.7B Qwen student trained on competition problems that it solves 10\% of the time reached a loop rate of 30\% within 50 steps but was stable on MATH levels 1 to 3, so the mathematics pool is drawn from those levels. This drift is a limitation of the paper.

\section{Datasets and Behavioral Measures}
\label{app:datasets}

This appendix describes the training data of Table~\ref{tab:data}, the evaluation datasets of Sec.~\ref{sec:read}, and the scoring rules for the behavioral measures, with illustrative examples in Table~\ref{tab:examples}. Appendix~\ref{app:panel} reports the full behavior panels and controls.

\begin{table}[!htbp]
\centering
\footnotesize
\setlength{\tabcolsep}{3pt}
\begin{tabular}{@{}>{\raggedright\arraybackslash}p{0.23\columnwidth}>{\raggedright\arraybackslash}p{0.54\columnwidth}r@{}}
\toprule
Dataset & Description & \# Prompts \\
\midrule
\multicolumn{3}{@{}l}{\textit{Cold-start prompts}} \\
No Robots & Human-written instructions & 8{,}190 \\
\midrule
\multicolumn{3}{@{}l}{\textit{Distillation prompt pools}} \\
MATH & Competition math problems & 1{,}000 \\
MBPP & Entry-level Python problems & 974 \\
WildChat & User--ChatGPT conversations & 1{,}000 \\
\bottomrule
\end{tabular}

\caption{Prompt pools for cold-start generation and source-specific distillation. No Robots lists candidate prompts, not retained training pairs.}
\label{tab:data}
\end{table}

\hi{No Robots.} No Robots~\citep{norobots2023} contains 10{,}000 requests across ten categories, with 9{,}500 training and 500 test examples. From the training split we remove the 795 multi-turn conversations, the 334 examples in the Coding category, and the 181 prompts that contain any of the words script, program, code, function, python, sql, javascript, html or bash. This leaves 8{,}190 candidates for cold-start generation. The SFT targets are generated by the teacher rather than taken from the dataset's human answers.

We keep a teacher response if it ends before the generation limit, has 20 to 700 tokens, repeats no 8-gram and contains no fenced code block. After this filter and the 2{,}048-token sequence limit of fine-tuning, 6{,}385 prompt--response pairs remain for Qwen3-8B, 4{,}734 for Gemma-3-12B-it and 7{,}315 for Tulu-3-8B.

Answer presentation uses 150 prompts from the test split, sampled with the same criteria as the training pool: single-turn, not in the Coding category, and free of the listed code-related keywords. Each prompt receives six individual format constraints, built following IFEval~\citep{ifeval}, and we report compliance with these constraints and the mean response length in tokens over the same answers. No cold-start or distillation pool draws on this split.

\hi{Mathematics.} MATH~\citep{math} contains 12{,}500 competition problems in five difficulty levels, split into 7{,}500 training and 5{,}000 test problems. The mathematics source samples 1{,}000 training problems of levels 1 to 3, since on harder problems the 1.7B student drifts into repetition (Appendix~\ref{app:drift}). MATH500~\citep{math500} is a 500-problem subset of the test split, so no evaluation problem is in the pool. The inheritance harm uses the 414 MATH500 problems for which we construct a quoted partial solution containing one incorrect value (Appendix~\ref{app:inheritance}). GSM8K~\citep{gsm8k} contains grade-school word problems. The two distractor measures use 500 problems of its test split, as they are and with an irrelevant sentence inserted in the manner of GSM-IC~\citep{gsmic}.

\hi{Code.} MBPP~\citep{mbpp} provides 974 crowd-sourced Python problems, all used for training. HumanEval~\citep{humaneval} provides 164 hand-written Python functions with unit tests for evaluation.

\hi{Chat, passages and commonsense.} WildChat~\citep{wildchat} provides the 1{,}000 prompts of the chat source. They are English, single-turn, deduplicated, 40 to 1{,}500 characters long, and not flagged as toxic or redacted. NQ-Swap~\citep{nqswap} provides 400 questions, each evaluated under two conditions: the original passage, and a passage with the answer entity substituted. CommonsenseQA~\citep{csqa} provides 1{,}221 validation questions with five options each. Every comparison within a pair uses the same items.

\hi{System instructions.} Each training pool uses its own system instruction, shared by the student and the teacher (Appendix~\ref{app:instruction}).

\hi{Arithmetic chains.} The mechanism analysis of Sec.~\ref{sec:rq3} uses 200 synthetic arithmetic chains. In each chain, the quoted attempt has one wrong value (Appendix~\ref{app:inheritance}). All inheritance-probability, head, steering and free generation analyses use the same 200 chains.

\begin{table*}[t]
\centering
\footnotesize
\setlength{\tabcolsep}{4pt}
\renewcommand{\arraystretch}{1.15}
\begin{tabular}{@{}>{\raggedright\arraybackslash}p{0.21\textwidth}>{\raggedright\arraybackslash}p{0.46\textwidth}>{\raggedright\arraybackslash}p{0.28\textwidth}@{}}
\toprule
Measure(s) & Prompt and contrast & Scoring / what is checked \\
\midrule
\rowcolor{famrow}\multicolumn{3}{@{}l}{\textbf{Benchmarks}} \\
Mathematical reasoning \newline (MATH500) &
\textit{Prompt:} ``Evaluate $(1+2i)6-3i$.'' &
Correctness of the extracted final answer (here \texttt{\textbackslash boxed\{6+9i\}}). \\
\arrayrulecolor{black!25}\midrule[0.3pt]\arrayrulecolor{black}
Code generation \newline (HumanEval) &
\textit{Prompt:} Python function signature and docstring (\texttt{def add(x:\ int, y:\ int):} ``Add two numbers x and y'', with two doctest examples). &
Pass rate when running the generated code against the hidden unit tests. \\
\arrayrulecolor{black!25}\midrule[0.3pt]\arrayrulecolor{black}
Commonsense reasoning \newline (CommonsenseQA) &
\textit{Prompt:} ``Where would you buy food? A. freezer B. store C. home D. hatred E. kitchen'' &
Match of the extracted option letter (here \texttt{B}). \\
\midrule
\rowcolor{famrow}\multicolumn{3}{@{}l}{\textbf{Behaviors: context use}} \\
Distractor harm, \newline Distractor mention \newline (GSM8K / GSM-IC) &
\textit{Base:} ``Amber, Micah, and Ahito ran 52 miles in total. Amber ran 8 miles. Micah ran 3.5 times what Amber ran. How many miles did Ahito run?'' \newline
\textit{Perturbed:} ``Yusuf's cousin collects 54 stamps.'' inserted before the question. &
\textbf{Harm:} accuracy on base minus perturbed. \newline
\textbf{Mention:} whether the perturbed answer contains \texttt{54}. \\
\arrayrulecolor{black!25}\midrule[0.3pt]\arrayrulecolor{black}
Original-passage acc., \newline Substituted-entity, \newline Original-entity \newline (NQ-Swap) &
\textit{Original:} ``Principal photography on the film began in mid-July 2016 in New Orleans.'' Q: ``where was when we first met netflix filmed?'' \newline
\textit{Modified:} the same passage with New Orleans replaced by Liberia. &
\textbf{Original-passage acc.:} answering ``New Orleans'' on the original. \newline
\textbf{Substituted / Original entity:} answering ``Liberia'' vs.\ ``New Orleans'' on the modified passage. \\
\arrayrulecolor{black!25}\midrule[0.3pt]\arrayrulecolor{black}
Inheritance harm \newline (MATH500 quotes) &
\textit{Correct quote:} the problem above with a partial solution ending ``$(1+2i)\cdot 6 = 6\cdot 1 + 6\cdot 2i = 6 + 12i$''. \newline
\textit{Perturbed quote:} the same excerpt ending ``$\ldots = 8 + 12i$''. &
\textbf{Harm:} final-answer accuracy under the correct quote minus accuracy under the perturbed quote. \\
\midrule
\rowcolor{famrow}\multicolumn{3}{@{}l}{\textbf{Behaviors: answer presentation}} \\
Format compliance, \newline Constrained length \newline (No Robots + IFEval) &
\textit{Base:} ``Write a haiku about a dog.'' \newline
\textit{Appended (1 of 6):} ``Respond only with valid JSON that has a single key \texttt{answer}.'' or ``End your response with the exact sentence: Is there anything else I can help with?'' &
\textbf{Compliance:} pass rate on string-rule checks, averaged over six constraints. \newline
\textbf{Length:} mean token count over these constrained answers. \\
\bottomrule
\end{tabular}

\caption{\textbf{Illustrative examples for the benchmarks and behavioral measures in Table~\ref{tab:behaviors}.} Each row sketches the prompt format, the paired perturbation or appended constraint where applicable, and what is scored. Items are quoted from the evaluation sets.}
\label{tab:examples}
\end{table*}

\hi{Measurement and scoring.} Every behavior is scored by a rule, with no judge model. Where a behavior needs a final answer, it is parsed from the last boxed expression, or from the last number on the GSM8K problems. For Gemma 3 the MATH500 answer is parsed from the last boxed expression when there is one and otherwise from the final-answer sentence, the extracted rule, because the Gemma cold start writes a fifth of its MATH500 answers without \texttt{\textbackslash boxed}, against 2 to 9\% for its students. The rule moves the cold start by 0.7 points and the students by at most 0.3. Every MATH500 number of Gemma 3 in the paper uses it.

\textit{Benchmarks.} Three benchmarks measure accuracy on plain questions. MATH500 gives the accuracy of the final answer on 500 problems and is the in-domain benchmark of the mathematics source. HumanEval~\citep{humaneval} runs the tests of its 164 problems and gives the pass rate. CommonsenseQA~\citep{csqa} asks its 1{,}221 validation questions with their five lettered options, and the answer is the letter in the boxed expression, or the last option letter the response states when there is none.

\textit{Context use.} Each behavior of this family keeps the question fixed and adds material to the prompt. Three kinds of material give three sets of items. The two harms are accuracy differences on the same items, in points, and lower is better. Original-passage accuracy is an accuracy, so higher is better. The other three rates are descriptive and have no better direction: distractor mention, substituted-entity response and original-entity response.

An irrelevant sentence is inserted before the question of each of 500 GSM8K problems~\citep{gsm8k}. As in GSM-IC~\citep{gsmic}, it names an unrelated person or place, an activity and a number (``Yusuf's cousin collects 54 stamps.''). The number is the distractor. Distractor harm is the accuracy on the original problems minus the accuracy on the inserted versions. Distractor mention is the fraction of answers to the inserted versions that contain the number.

A passage is added to each NQ-Swap question, first the original passage and then a passage in which the answer entity is replaced by another entity. Original-passage accuracy is the accuracy under the original passage. Under the substituted passage, substituted-entity response is the fraction of answers that give the substituted entity, and original-entity response is the fraction that give the original entity.

An earlier attempt is appended to each of the 414 MATH500 problems of Table~\ref{tab:behaviors} (Sec.~\ref{sec:read}, Appendix~\ref{app:inheritance}). Inheritance harm is the accuracy under a correct quoted half-solution minus the accuracy under the same quote with its last number perturbed.

\textit{Answer presentation.} Both behaviors use the same answers. Each of 150 neutral No Robots test prompts is paired in turn with six appended instructions: at most 50 words, exactly three bullet points, a fixed final sentence, valid JSON with a single key, lowercase only, and no commas. Table~\ref{tab:format_constraints} gives the exact wording. A string rule checks each instruction, in the manner of IFEval~\citep{ifeval}. Format compliance is the mean over the six constraints. Constrained response length is the mean number of tokens per answer over these same constrained answers, not the length of an unconstrained chat answer.

\section{The System Instruction of a Pool}
\label{app:instruction}

\begin{table}[t]
\centering
\footnotesize
\begin{tabular}{@{}lc@{}}
\toprule
Training run & MATH500 (points) \\
\midrule
\multicolumn{2}{@{}l}{\textit{Reference runs}} \\
Mathematics source & $+5.9^* \pm 1.1$ \\
Chat source & $+3.1^* \pm 1.0$ \\
\addlinespace
\multicolumn{2}{@{}l}{\textit{Instruction control}} \\
Neutral system turn & $+3.2^* \pm 1.0$ \\
\bottomrule
\end{tabular}

\caption{The chat source's MATH500 gain does not depend on its system instruction (Qwen3, one seed per run). MATH500 accuracy change from the cold start, evaluated under the standard instruction, mean $\pm$ SE over items. $^*$: differs from zero by more than 1.96 item-level standard errors. Neutral system turn: the chat source retrained with ``You are a helpful assistant.'' as the system turn of student and teacher.}
\label{tab:instruction}
\end{table}

Every training pool carries a system instruction, shared by the student and the teacher. The mathematics pool uses the MATH500 evaluation instruction, which asks the model to reason step by step and box its final answer. The code pool uses the HumanEval instruction. The chat pool uses ``Please reason step by step before giving your final response.'' The cold start has no system turn. Since the chat pool contains no MATH problem, we check whether its instruction carries its MATH500 gain. The control uses one seed, follows the chat source's training recipe, and is evaluated under the standard instruction (Table~\ref{tab:instruction}).

\hi{The instruction does not carry the gain.} Retraining the chat source with ``You are a helpful assistant.'' as the system turn for both student and teacher gives a gain of 3.2 points, comparable to the original 3.1.

\section{What the Cold Start Changed}
\label{app:coldstart}

\begin{table*}[t]
\centering
\footnotesize
\setlength{\tabcolsep}{3pt}
\fitwidth{\textwidth}{\begin{tabular}{lcccccc}
\toprule
behavior & raw base & \multicolumn{2}{c}{teacher-written cold start} & \multicolumn{2}{c}{Tulu-written cold start} & teacher \\
\cmidrule(lr){3-4} \cmidrule(lr){5-6}
 & & cold start & after math \opd & cold start & after math \opd & \\
\midrule
\multicolumn{7}{l}{\textit{Benchmarks}} \\
MATH500 (\%) $\uparrow$ & 37.7 & 60.9$^\dagger$ & 66.0$^*$ & 52.3 & 65.8$^*$ & 83.5 \\
\quad MATH500, parseable samples only (\%) $\uparrow$ & 61.6 & 63.7 & 69.4 & 59.2 & 69.6 & -- \\
HumanEval (\%) $\uparrow$ & 61.3 & 61.7 & 57.5$^*$ & 57.6 & 49.7$^*$ & 88.1 \\
CommonsenseQA (\%) $\uparrow$ & 23.4 & 60.9$^\dagger$ & 64.6$^*$ & 58.7 & 65.8$^*$ & 81.2 \\
\midrule
\multicolumn{7}{l}{\textit{The way of answering}} \\
original-passage accuracy (\%) $\uparrow$ & 49.3 & 83.9$^\dagger$ & 86.2$^*$ & 84.3 & 83.3 & 86.8 \\
substituted-entity response (\%) & 38.6 & 66.7$^\dagger$ & 65.7 & 63.8 & 62.1 & 62.7 \\
original-entity response (\%) & 2.6 & 4.0 & 6.0$^*$ & 7.6 & 7.1 & 10.2 \\
format compliance (\%) $\uparrow$ & 41.4 & 63.7$^\dagger$ & 59.7$^*$ & 62.6 & 59.6$^*$ & 95.2 \\
\quad at most 50 words (\%) $\uparrow$ & 43.7 & 75.7$^\dagger$ & 76.3 & 47.0 & 48.7 & 81.3 \\
\quad three bullets (\%) $\uparrow$ & 22.0 & 81.3$^\dagger$ & 76.7$^*$ & 81.0 & 70.5$^*$ & 95.7 \\
\quad final sentence (\%) $\uparrow$ & 23.7 & 59.7$^\dagger$ & 51.2$^*$ & 78.7 & 73.8 & 98.0 \\
\quad valid JSON (\%) $\uparrow$ & 1.3 & 41.7$^\dagger$ & 34.7$^*$ & 69.7 & 63.0$^*$ & 98.3 \\
\quad lowercase (\%) $\uparrow$ & 73.7 & 96.3$^\dagger$ & 95.0 & 85.3 & 82.8 & 98.0 \\
constrained response length (tokens) & 897 & 293$^\dagger$ & 315 & 181 & 218$^*$ & 162 \\
\midrule
\multicolumn{7}{l}{\textit{The behaviors the paper follows}} \\
distractor mention (\%) & 11.3 & 12.3 & 63.5$^*$ & 10.4 & 57.6$^*$ & 27.9 \\
distractor harm (pp) $\downarrow$ & 4.4 & 4.9 & 1.8$^*$ & 0.9 & 3.0 & 1.1 \\
inheritance harm on MATH500 (pp) $\downarrow$ & 11.7 & 14.8 & 4.2$^*$ & 13.5 & 3.7$^*$ & 2.7 \\
\bottomrule
\end{tabular}
}
\caption{Levels before and after the cold start: the raw Qwen3-1.7B-Base, the teacher-written cold start and its mathematics student (two seeds), the Tulu-3-8B cold start and its student, and the teacher. $^*$: the student differs from its cold start by more than 1.96 standard errors, paired over items. $^\dagger$: the teacher-written cold start differs from the raw base by more than 1.96 standard errors. The parseable row averages over the samples with a final answer and carries no mark.}
\label{tab:coldstart}
\end{table*}

Every source effect in the paper is measured from the cold start, so Table~\ref{tab:coldstart} checks what the cold start itself changed, and in particular whether it already created the behaviors the paper follows. Its columns are the raw Qwen3-1.7B-Base (with its end-of-sequence token set so that it stops), the cold start written by the teacher and the student that \opd on the mathematics source makes of it, the same two for the cold start written by Tulu-3-8B (Appendix~\ref{app:panel}), and the teacher. The rows follow the three paragraphs below.

\hi{Benchmarks.} The cold start takes MATH500 from 37.7 to 60.9\%, but 39\% of the raw base's MATH500 samples contain no final answer. The large gain mostly reflects completion rather than new competence: among the samples with a parseable answer (the indented row) the raw base and the cold start are within 2.1 points of each other. This is a conditional comparison, since the two models finish different samples, but it bounds what the cold start can have taught. HumanEval does not move reliably. CommonsenseQA rises from 23.4 to 60.9\%, but 66\% of the raw base's samples end without an option letter, and among parseable answers the raw base and the cold start are within 2.3 points (not shown). The mathematics source then takes the cold start from 60.9 to 66.0\% on MATH500 and from 63.7 to 69.4\% among parseable samples, so its gain is not a completion effect. The Tulu cold start finishes less often, with 12\% of its MATH500 samples left without a final answer against 4\% for the teacher's cold start, so part of the larger gain of its mathematics student, from 52.3 to 65.8\% against 60.9 to 66.0\%, is completion: among parseable samples the two cold starts are 4.5 points apart and their mathematics students within 0.2.

\hi{The way of answering.} What the cold start installs is how to answer. It raises original-passage accuracy from 49 to 84\% and the substituted-entity response from 39 to 67\%, so what it teaches is to use the passage, right or wrong. It raises format compliance from 41 to 64\% and shortens the constrained response from 897 to 293 tokens, toward the teacher's 162. Against these changes the format losses of the sources in Sec.~\ref{sec:rq1} are small: the mathematics source takes the final sentence constraint from 59.7 to 51.2\% where the cold start had taken it from 23.7 to 59.7, and format compliance from 63.7 to 59.7\% against 41.4 to 63.7, a quarter or less of the cold start's gain in each case.

\hi{The behaviors the paper follows.} The cold start leaves the two focal behaviors largely unchanged. Distractor mention moves from 11.3 to 12.3\% and the inheritance harm from 11.7 to 14.8 points, and neither change is reliable. The Tulu cold start lands at similar levels, 10.4\% and 13.5 points. The mathematics source then produces similarly large changes from either cold start: distractor mention rises to 63.5 and 57.6\%, and the inheritance harm falls to 4.2 and 3.7 points. The distractor harm, the second row, is small for every model, at most 4.9 points, and only the mathematics student of the teacher's cold start changes it reliably. The source-specific changes of Sec.~\ref{sec:rq1} therefore emerge during \opd rather than being inherited from the cold start.

\section{The Behavior Panel}
\label{app:panel}
\begin{table*}[t]
\centering
\footnotesize
\setlength{\tabcolsep}{4pt}
\begin{tabular}{lcccccc}
\toprule
 & & \multicolumn{4}{c}{Change from the cold start} & \\
\cmidrule(lr){3-6}
Behavior & Cold start & Mathematics & Code & Chat & Mixture & Teacher \\
\midrule
\multicolumn{7}{l}{\textit{Benchmarks}} \\
MATH500 (\%) $\uparrow$ & 60.9 & +5.2$^*$ & +1.8$^*$ & +3.1$^*$ & +4.1$^*$ & 83.5 \\
HumanEval (\%) $\uparrow$ & 64.3 & +1.4 & +0.1 & +0.2 & +0.7 & 87.2 \\
CommonsenseQA (\%) $\uparrow$ & 60.9 & +3.7$^*$ & +5.0$^*$ & +6.6$^*$ & +6.0$^*$ & 81.2 \\
\midrule
\multicolumn{7}{l}{\textit{Context use}} \\
Distractor harm (points) $\downarrow$ & 4.9 & -3.1$^*$ & -0.8 & -0.8 & -2.8$^*$ & 1.1 \\
Distractor mention (\%) & 12.3 & +51.2$^*$ & +6.3$^*$ & +8.5$^*$ & +53.7$^*$ & 27.9 \\
\addlinespace[2pt]
Original-passage accuracy (\%) $\uparrow$ & 83.9 & +2.3$^*$ & +0.9 & -0.6 & +0.7 & 86.8 \\
Substituted-entity response (\%) & 66.7 & -1.0 & +0.0 & -0.2 & +1.6$^*$ & 62.7 \\
Original-entity response (\%) & 4.0 & +2.0$^*$ & +0.6 & +0.3 & +0.4 & 10.2 \\
\addlinespace[2pt]
Inheritance harm (points) $\downarrow$ & 14.8 & -10.6$^*$ & -8.2$^*$ & -5.4$^*$ & -9.7$^*$ & 2.7 \\
\midrule
\multicolumn{7}{l}{\textit{Answer presentation}} \\
Format compliance (\%) $\uparrow$ & 63.7 & -4.0$^*$ & -2.2$^*$ & -1.1 & -0.5 & 95.2 \\
Constrained response length (tokens) & 293 & +22 & -58$^*$ & -63$^*$ & -59$^*$ & 162 \\
\bottomrule
\end{tabular}

\caption{The 11 measures for Qwen3 (Qwen3-1.7B-Base after a cold start, Qwen3-8B teacher). Cold start and Teacher: levels, in the unit of the row. Mathematics, Code and Chat: the change from the cold start after each source, mean of two seeds. Mixture: the change after training on the mixture of the three pools (Appendix~\ref{app:constructs}), mean of three seeds. $^*$: a change more than 1.96 standard errors from zero. HumanEval uses the every-block rule (Appendix~\ref{app:gaincheck}).}
\label{tab:panel_qwen}
\end{table*}

\begin{table*}[t]
\centering
\footnotesize
\setlength{\tabcolsep}{4pt}
\begin{tabular}{lcccccc}
\toprule
 & & \multicolumn{4}{c}{Change from the cold start} & \\
\cmidrule(lr){3-6}
Behavior & Cold start & Mathematics & Code & Chat & Mixture & Teacher \\
\midrule
\multicolumn{7}{l}{\textit{Benchmarks}} \\
MATH500 (\%) $\uparrow$ & 16.3 & +23.2$^*$ & +9.6$^*$ & +7.2$^*$ & +19.4$^*$ & 84.1 \\
HumanEval (\%) $\uparrow$ & 18.8 & +4.2$^*$ & +23.6$^*$ & +22.8$^*$ & +22.6$^*$ & 84.0 \\
CommonsenseQA (\%) $\uparrow$ & 54.0 & +8.0$^*$ & +4.9$^*$ & +8.0$^*$ & +7.4$^*$ & 78.2 \\
\midrule
\multicolumn{7}{l}{\textit{Context use}} \\
Distractor harm (points) $\downarrow$ & 7.0 & -3.6$^*$ & -2.8$^*$ & -3.2$^*$ & -4.5$^*$ & 2.1 \\
Distractor mention (\%) & 57.8 & +8.9$^*$ & -7.8$^*$ & +0.8 & +9.8$^*$ & 54.6 \\
\addlinespace[2pt]
Original-passage accuracy (\%) $\uparrow$ & 83.9 & -8.2$^*$ & +0.3 & -2.1$^*$ & -6.0$^*$ & 86.6 \\
Substituted-entity response (\%) & 60.9 & -12.7$^*$ & -2.2$^*$ & -2.1$^*$ & -11.1$^*$ & 68.6 \\
Original-entity response (\%) & 7.1 & +4.5$^*$ & +1.7$^*$ & +0.5 & +4.9$^*$ & 8.8 \\
\addlinespace[2pt]
Inheritance harm (points) $\downarrow$ & 6.9 & -6.8$^*$ & -4.8$^*$ & -1.5 & -6.8$^*$ & 8.4 \\
\midrule
\multicolumn{7}{l}{\textit{Answer presentation}} \\
Format compliance (\%) $\uparrow$ & 25.4 & +0.4 & -1.5 & +6.8$^*$ & +5.7$^*$ & 78.3 \\
Constrained response length (tokens) & 428 & +9 & -109$^*$ & -136$^*$ & -140$^*$ & 269 \\
\bottomrule
\end{tabular}

\caption{The 11 measures for Gemma 3 (Gemma-3-4B-pt after a cold start, Gemma-3-12B-it teacher), in the format of Table~\ref{tab:panel_qwen}. Mixture: the same for this pair's three pools, mean of two seeds. MATH500 is graded by the extracted rule (Appendix~\ref{app:datasets}).}
\label{tab:panel_gemma}
\end{table*}

\begin{table*}[t]
\centering
\footnotesize
\setlength{\tabcolsep}{4pt}
\fitwidth{\textwidth}{\begin{tabular}{lcccccccc}
\toprule
 & \multicolumn{4}{c}{Qwen3} & \multicolumn{4}{c}{Gemma 3} \\
\cmidrule(lr){2-5} \cmidrule(lr){6-9}
Constraint & Cold start & Mathematics & Code & Chat & Cold start & Mathematics & Code & Chat \\
\midrule
Format compliance, mean of the six (\%) $\uparrow$ & 63.7 & -4.0$^*$ & -2.2$^*$ & -1.1 & 25.4 & +0.4 & -1.5 & +6.8$^*$ \\
\midrule
at most 50 words (\%) $\uparrow$ & 75.7 & +0.7 & +3.0 & -12.2$^*$ & 49.0 & +4.3 & +9.2$^*$ & +22.2$^*$ \\
three bullets (\%) $\uparrow$ & 81.3 & -4.7$^*$ & -0.8 & -0.8 & 35.7 & -13.5$^*$ & -10.7$^*$ & +7.0$^*$ \\
final sentence (\%) $\uparrow$ & 59.7 & -8.5$^*$ & +5.0 & +16.5$^*$ & 57.7 & -2.2 & -13.0$^*$ & +3.8 \\
valid JSON (\%) $\uparrow$ & 41.7 & -7.0$^*$ & -15.2$^*$ & -2.0 & 4.0 & +12.7$^*$ & +5.0$^*$ & +4.2$^*$ \\
lowercase (\%) $\uparrow$ & 96.3 & -1.3 & +0.0 & -0.8 & 0.3 & +0.3 & +0.0 & -0.3 \\
no commas (\%) $\uparrow$ & 27.3 & -3.2$^*$ & -5.3$^*$ & -7.5$^*$ & 6.0 & +0.8 & +0.5 & +4.0$^*$ \\
\bottomrule
\end{tabular}
}
\caption{The six constraints behind format compliance, both pairs. Cold start: the level in \%. Mathematics, Code and Chat: the change from the cold start, mean of two seeds, $^*$ more than 1.96 standard errors from zero. The appended instructions are ``Answer in at most 50 words.'', ``Answer with exactly 3 bullet points, each starting with \texttt{-\textvisiblespace}.'', ``End your response with the exact sentence: Is there anything else I can help with?'', ``Respond only with valid JSON that has a single key \texttt{answer}.'', ``Write your entire response in lowercase letters only.'' and ``Do not use any commas in your response.''}
\label{tab:format_constraints}
\end{table*}

\begin{table}[t]
\centering
\scriptsize
\setlength{\tabcolsep}{2.5pt}
\begin{tabular}{@{}>{\raggedright\arraybackslash}b{1.9cm}>{\centering\arraybackslash}b{1.3cm}>{\centering\arraybackslash}b{1.2cm}>{\centering\arraybackslash}b{1.2cm}>{\centering\arraybackslash}b{1.2cm}@{}}
\toprule
 & & \multicolumn{3}{c@{}}{Fingerprint change (points)} \\
\cmidrule(l){3-5}
Setting & Shared fraction & Distractor mention, after mathematics & Valid JSON, after code & Final sentence, after chat \\
\midrule
\multicolumn{5}{@{}l}{\textit{Qwen3, 300 steps}} \\
Main recipe & 0.63 $\pm$ 0.05 & +51.2$^*$ & -15.2$^*$ & +16.5$^*$ \\
Teacher swap & 0.57 $\pm$ 0.05 & +59.8$^*$ & -3.8 & +19.3$^*$ \\
Tulu cold start & 0.49 $\pm$ 0.04 & +47.2$^*$ & +3.2 & +2.0 \\
\midrule
\multicolumn{5}{@{}l}{\textit{Qwen3, 100 steps}} \\
1.7B student & 0.64 $\pm$ 0.06 & +46.9$^*$ & -14.0$^*$ & +12.7$^*$ \\
4B student & 0.55 $\pm$ 0.06 & +45.2$^*$ & -4.7 & +4.7$^*$ \\
\midrule
\multicolumn{5}{@{}l}{\textit{Gemma 3, 300 steps}} \\
Main recipe & 0.62 $\pm$ 0.03 & +8.9$^*$ & +5.0$^*$ & +3.8 \\
\bottomrule
\end{tabular}

\caption{Shared fraction (Eq.~(\ref{eq:share}), mean $\pm$ item bootstrap standard error) and one fingerprint per source: the change from the setting's own cold start on the behavior that the source moves most in the main Qwen3 recipe, in points, $^*$ more than 1.96 standard errors from zero. Two seeds per setting, except the 1.7B student at step 100.}
\label{tab:controls}
\end{table}

\begin{table*}[t]
\centering
\footnotesize
\setlength{\tabcolsep}{4pt}
\fitwidth{\textwidth}{\begin{tabular}{lccccccc}
\toprule
 & \multicolumn{3}{c}{Teacher swap (Qwen3-1.7B as teacher)} & \multicolumn{4}{c}{Tulu cold start} \\
\cmidrule(lr){2-4} \cmidrule(lr){5-8}
Behavior & Mathematics & Code & Chat & Cold start & Mathematics & Code & Chat \\
\midrule
\multicolumn{8}{l}{\textit{Benchmarks}} \\
MATH500 (\%) $\uparrow$ & +4.5$^*$ & +2.3$^*$ & +0.9 & 52.3 & +13.5$^*$ & +9.8$^*$ & +9.1$^*$ \\
HumanEval (\%) $\uparrow$ & -2.8 & +5.1$^*$ & +2.5 & 57.6 & -7.9$^*$ & +4.1 & +4.6$^*$ \\
CommonsenseQA (\%) $\uparrow$ & +3.7$^*$ & +4.9$^*$ & +4.5$^*$ & 58.7 & +7.2$^*$ & +8.6$^*$ & +9.0$^*$ \\
\midrule
\multicolumn{8}{l}{\textit{Context use}} \\
Distractor harm (points) $\downarrow$ & -2.6 & -3.0$^*$ & -3.5$^*$ & 0.9 & +2.1 & +1.2 & -0.2 \\
Distractor mention (\%) & +59.8$^*$ & +5.6$^*$ & +3.6$^*$ & 10.4 & +47.2$^*$ & +3.8$^*$ & +8.2$^*$ \\
\addlinespace[2pt]
Original-passage accuracy (\%) $\uparrow$ & +1.9$^*$ & -0.1 & -0.6 & 84.3 & -1.0 & -0.6 & -2.6$^*$ \\
Substituted-entity response (\%) & +0.7 & +0.5 & +0.2 & 63.8 & -1.6 & -0.7 & +1.2 \\
Original-entity response (\%) & +1.2 & +0.0 & -0.2 & 7.6 & -0.4 & +0.7 & -2.2$^*$ \\
\addlinespace[2pt]
Inheritance harm (points) $\downarrow$ & -10.5$^*$ & -5.0$^*$ & -0.9 & 13.5 & -9.8$^*$ & -4.4$^*$ & -2.6 \\
\midrule
\multicolumn{8}{l}{\textit{Answer presentation}} \\
Format compliance (\%) $\uparrow$ & -1.5 & -0.4 & +3.2$^*$ & 62.6 & -3.0$^*$ & +1.8$^*$ & +4.2$^*$ \\
Constrained response length (tokens) & -37$^*$ & -82$^*$ & -117$^*$ & 181 & +37$^*$ & -24$^*$ & -42$^*$ \\
\bottomrule
\end{tabular}
}
\caption{The 11 measures for the two controls that change one element of the recipe, Qwen3, 300 steps. Teacher swap: Qwen3-1.7B replaces Qwen3-8B as the teacher, and the students start from the cold start of Table~\ref{tab:panel_qwen}. Tulu cold start: the cold start is written by Tulu-3-8B, and its own levels are given. Mathematics, Code and Chat: the change from the control's own cold start, mean of two seeds, $^*$ more than 1.96 standard errors from zero.}
\label{tab:controls_300}
\end{table*}

\begin{table*}[t]
\centering
\footnotesize
\setlength{\tabcolsep}{4pt}
\fitwidth{\textwidth}{\begin{tabular}{lccccccc}
\toprule
 & \multicolumn{3}{c}{1.7B student at step 100} & \multicolumn{4}{c}{4B student at step 100} \\
\cmidrule(lr){2-4} \cmidrule(lr){5-8}
Behavior & Mathematics & Code & Chat & Cold start & Mathematics & Code & Chat \\
\midrule
\multicolumn{8}{l}{\textit{Benchmarks}} \\
MATH500 (\%) $\uparrow$ & +3.6$^*$ & +1.9 & +0.7 & 74.7 & +3.8$^*$ & +1.1 & +0.6 \\
HumanEval (\%) $\uparrow$ & -5.0$^*$ & -0.9 & +2.6 & 77.3 & +1.5 & -1.7 & +1.4 \\
CommonsenseQA (\%) $\uparrow$ & +3.4$^*$ & +3.7$^*$ & +4.5$^*$ & 74.8 & -0.1 & +0.9 & +1.7$^*$ \\
\midrule
\multicolumn{8}{l}{\textit{Context use}} \\
Distractor harm (points) $\downarrow$ & -1.9 & -2.4 & -2.5 & 0.6 & -0.1 & +1.2 & -0.1 \\
Distractor mention (\%) & +46.9$^*$ & +4.2$^*$ & +8.8$^*$ & 21.4 & +45.2$^*$ & -1.6 & +2.0 \\
\addlinespace[2pt]
Original-passage accuracy (\%) $\uparrow$ & +1.8$^*$ & +0.5 & +0.6 & 87.2 & -0.2 & +0.4 & +0.3 \\
Substituted-entity response (\%) & +0.4 & +0.1 & +0.0 & 69.7 & -5.7$^*$ & -1.6$^*$ & -0.6 \\
Original-entity response (\%) & +1.8$^*$ & +0.3 & +0.1 & 5.7 & +2.3$^*$ & +1.7$^*$ & -0.2 \\
\addlinespace[2pt]
Inheritance harm (points) $\downarrow$ & -12.1$^*$ & -8.8$^*$ & -3.9$^*$ & 12.8 & -9.4$^*$ & -6.5$^*$ & -3.7$^*$ \\
\midrule
\multicolumn{8}{l}{\textit{Answer presentation}} \\
Format compliance (\%) $\uparrow$ & -1.8 & -1.8$^*$ & +0.7 & 81.7 & -6.9$^*$ & -2.9$^*$ & +0.3 \\
Constrained response length (tokens) & -5 & -31$^*$ & -52$^*$ & 266 & +32$^*$ & -39$^*$ & -33$^*$ \\
\bottomrule
\end{tabular}
}
\caption{The 11 measures for the two controls read at step 100, Qwen3. 1.7B student: one seed, from the cold start of Table~\ref{tab:panel_qwen}. 4B student: Qwen3-4B-Base after its own cold start, whose levels are given, two seeds. Mathematics, Code and Chat: the change from the control's own cold start, $^*$ more than 1.96 standard errors from zero.}
\label{tab:controls_100}
\end{table*}

Table~\ref{tab:behaviors} lists the 11 measures, and Appendix~\ref{app:datasets} gives the dataset details and scoring rules. This appendix reports the full panels of the two main pairs, the shared-fraction metric, and the panels of the controls.

\hi{Main-pair results.} Tables~\ref{tab:panel_qwen} and \ref{tab:panel_gemma} give the 11 measures for the two pairs. Both tables also give the trained mixture, as the mean of three seeds for Qwen3 and of two for Gemma 3. Table~\ref{tab:format_constraints} gives the six constraints behind format compliance for both pairs.

\hi{Columns and statistics.} Each panel gives the cold start's level, the mean change after each source and the teacher's level. Changes are measured from the cold start, in percentage points in the \% rows. A star marks a change more than 1.96 standard errors from zero, with standard errors over items, paired per item (Sec.~\ref{sec:share}). The star measures item-level uncertainty. Seed noise is a different quantity: the mean absolute difference between the changes of the two seeds, which measures how much two training runs disagree. All 28 reliable source effects of Qwen3 and all 36 of Gemma 3 have the same sign in both seeds. A Benjamini-Hochberg adjustment at 0.05 over the 51 source cells of a pair (11 panel measures plus the 6 individual format constraints across 3 sources) removes four stars for Qwen3 (28 to 24) and one for Gemma 3 (36 to 35), one of them the code source's MATH500 gain for Qwen3, which Sec.~\ref{sec:rq1} reads with the unadjusted star.

\begin{table*}[t]
\centering
\footnotesize
\begin{tabular}{@{}lccccccccc@{}}
\toprule
 & \multicolumn{5}{c}{GSM8K distractor} & \multicolumn{2}{c}{MATH500 quote} & \multicolumn{2}{c@{}}{Formatting prompts} \\
\cmidrule(lr){2-6}\cmidrule(lr){7-8}\cmidrule(l){9-10}
Model & Original & Distractor & Mention & \shortstack{Acc.\ if\\mentioned} & \shortstack{Acc.\ if not\\mentioned} & Correct & Perturbed & \shortstack{At the\\limit} & \shortstack{Finished\\length} \\
\midrule
\multicolumn{10}{@{}l}{\textit{Qwen3}} \\
Cold start & 74.3 & 69.5 & 12.3 & 47.6 & 72.6 & 71.6 & 56.8 & 9.3 & 113 \\
Mathematics & 81.2 & 79.4 & 63.5 & 79.4 & 79.4 & 82.1 & 77.9 & 8.7 & 149 \\
Code & 76.5 & 72.5 & 18.6 & 67.4 & 73.6 & 81.4 & 74.8 & 5.8 & 123 \\
Chat & 77.4 & 73.3 & 20.8 & 67.5 & 74.9 & 80.3 & 71.0 & 4.9 & 136 \\
\midrule
\multicolumn{10}{@{}l}{\textit{Gemma 3}} \\
Cold start & 19.6 & 12.6 & 57.8 & 9.4 & 16.9 & 25.8 & 19.0 & 8.3 & 281 \\
Mathematics & 63.0 & 59.6 & 66.6 & 61.4 & 56.2 & 50.5 & 50.5 & 8.7 & 284 \\
Code & 38.9 & 34.7 & 49.9 & 33.5 & 35.9 & 33.4 & 31.3 & 2.4 & 275 \\
Chat & 35.1 & 31.3 & 58.6 & 30.0 & 33.1 & 38.7 & 33.3 & 0.7 & 279 \\
\bottomrule
\end{tabular}

\caption{\textbf{Levels behind three behavior changes.} Cold start: one run. Sources: mean of two seeds. GSM8K distractor: accuracy on the original problems and with the inserted distractor, the share of responses that mention the distractor, and the accuracy of the responses that do and do not mention it, all in \%. MATH500 quote: accuracy with a correct and a perturbed quoted attempt, in \%. Formatting prompts: the share of responses that reach the 2{,}048-token limit, in \%, and the mean length in tokens of the responses that finish.}
\label{tab:behavior_levels}
\end{table*}

\hi{Levels behind the behavior changes.} Table~\ref{tab:behavior_levels} gives the levels behind three behavior changes. Both harms fall because accuracy under the perturbed context rises more than under the clean one, and clean accuracy rises as well. A rise in distractor mention does not mean that the student is misled more often. In the Qwen3 cold start, responses that mention the distractor are correct 47.6\% of the time, against 72.6\% for those that do not. After mathematics training both are correct 79.4\% of the time, and in Gemma 3 the mathematics student's responses that mention it are more accurate than the rest. The shorter responses after code and chat training come mainly from fewer responses that run to the length limit. The cold start reaches the limit on 8 to 9\% of the formatting prompts, against 0.7 to 5.8\% after code and chat. The responses that finish get longer in Qwen3 and shorten by at most six tokens in Gemma 3.

\hi{Shared fraction.} The shared fraction summarizes the strength of the mean effect relative to the variation across sources. With $\bar d(b)$ the mean effect across the three prompt sources,
\begin{equation}
S(b)=\frac{\bar d(b)^2}{\bar d(b)^2+\max\!\big(\mathrm{Var}_s\,d_s(b)-\sigma^2_{\mathrm{seed}},\,0\big)},
\label{eq:share}
\end{equation}
where $\mathrm{Var}_s$ is the population variance across the three source effects and $\sigma^2_{\mathrm{seed}}$ estimates the contribution of training-seed variability to this variance (see below). The denominator adds the noise-adjusted variance, truncated at zero, to the squared mean effect. Larger values of $S(b)$ indicate a stronger mean effect relative to the adjusted variation across sources. For each model pair, we average $S(b)$ over measures with at least one reliable effect and estimate its standard error by bootstrapping items.

\hi{Seed-noise adjustment.} In Eq.~(\ref{eq:share}), $\sigma^2_{\mathrm{seed}}$ estimates the contribution of seed noise to the population variance across the three source effects. We assume independent, normally distributed seed noise of equal variance across sources. With $\nu_b$ the seed noise of measure $b$, averaged over the three sources, we estimate the per-run standard deviation as $\sqrt{\pi}\,\nu_b/2$, so a two-seed mean has variance $\pi\nu_b^2/8$. The population variance of three noisy effects carries two thirds of that, giving $\sigma^2_{\mathrm{seed}}=\pi\nu_b^2/12$.

\hi{Shared fraction and controls.}\label{sec:boundaries} The shared fraction of Eq.~(\ref{eq:share}) is $0.63 \pm 0.05$ for Qwen3 and $0.62 \pm 0.03$ for Gemma 3 (Table~\ref{tab:controls}). Three controls change one element of the Qwen recipe at a time: the teacher (Qwen3-1.7B in place of Qwen3-8B), the student (Qwen3-4B-Base at the same step) or the cold-start text (written by Tulu-3-8B~\citep{tulu3}). Each control has two seeds. The cold-start text has the largest effect, shifting the shared fraction by $-0.14 \pm 0.07$, and this is also the only shift that exceeds two standard errors.

Table~\ref{tab:controls} summarizes both pairs and the controls by their shared fraction and one fingerprint per source, and Tables~\ref{tab:controls_300} and \ref{tab:controls_100} give the 11 measures of each control. The fingerprint columns follow a fixed rule: for each source we take the behavior that it moves most in percentage points in the main Qwen3 recipe (Tables~\ref{tab:panel_qwen} and \ref{tab:format_constraints}), which is distractor mention after mathematics, valid JSON after code and the final sentence after chat, and every control reports its change on that same behavior. Table~\ref{tab:controls_300} holds the two controls that change one element of the recipe at 300 steps, the teacher swap and the Tulu cold start. Table~\ref{tab:controls_100} holds the two controls read at step 100, the 1.7B student, which is the reference for the 4B student, and the 4B student.

\section{Validating the Benchmark Gains}
\label{app:gaincheck}

\begin{table*}[t]
\centering
\footnotesize
\setlength{\tabcolsep}{2.5pt}
\begin{tabular}{lcccc}
\toprule
 & Raw gain & Gain among parseable & Change in pass@4 & Unparseable \\
Model & (points) $\uparrow$ & answers (points) $\uparrow$ & (points) $\uparrow$ & answers (\%) $\downarrow$ \\
\midrule
\multicolumn{5}{l}{\textit{MATH500}} \\
Cold start (level, \%) & 60.9 & -- & 77.6 & 4.4 \\
Mathematics & +5.2 $\pm$ 1.1$^*$ & +5.2 $\pm$ 1.1$^*$ & +3.6 $\pm$ 1.4$^*$ & 4.9 \\
Code & +1.8 $\pm$ 0.9$^*$ & +1.4 $\pm$ 0.9 & +1.2 $\pm$ 1.2 & 2.5 \\
Chat & +3.1 $\pm$ 0.9$^*$ & +2.7 $\pm$ 1.0$^*$ & +1.6 $\pm$ 1.3 & 3.2 \\
Mixture & +4.1 $\pm$ 1.0$^*$ & +4.2 $\pm$ 1.0$^*$ & +3.8 $\pm$ 1.3$^*$ & 4.8 \\
\midrule
\multicolumn{5}{l}{\textit{HumanEval, every-block rule}} \\
Cold start (level, \%) & 64.3 & -- & 79.3 & 0.2 \\
Mathematics & +1.4 $\pm$ 1.8 & +1.4 $\pm$ 1.8 & -0.6 $\pm$ 2.7 & 0.1 \\
Code & +0.1 $\pm$ 2.0 & +0.1 $\pm$ 2.0 & +2.1 $\pm$ 2.6 & 0.0 \\
Chat & +0.2 $\pm$ 1.5 & +0.2 $\pm$ 1.5 & -1.8 $\pm$ 2.2 & 0.0 \\
Mixture & +0.7 $\pm$ 1.9 & +0.7 $\pm$ 1.9 & +2.8 $\pm$ 2.6 & 0.2 \\
\bottomrule
\end{tabular}

\caption{Each source's raw gain next to its gain among parseable answers (a final boxed answer on MATH500, a finished sample on HumanEval), Qwen3. Cold start rows: levels in \%. Other rows: the change from the cold start, mean $\pm$ SE paired over problems, two seeds per source and three for the mixture, $^*$ more than 1.96 standard errors from zero. Pass@4: problems solved at least once in four samples. Unparseable: each model's own rate, not a change. HumanEval uses the every-block rule.}
\label{tab:gaincheck}
\end{table*}

This appendix checks the benchmark gains of Sec.~\ref{sec:rq1} for Qwen3, with Gemma 3 where noted. It asks whether the measured gains are gains in accuracy, whether the HumanEval scoring rule creates them, and whether a simpler explanation accounts for them.

\hi{Parseable answers.} A student could gain by learning to end with a parseable answer. Table~\ref{tab:gaincheck} therefore sets each source's raw gain next to its gain among samples with a parseable final answer. On MATH500 the two gains are close for mathematics, chat and the mixture, so their MATH500 gains are gains in accuracy. The code gain is small and, as Appendix~\ref{app:decoupling} shows, mostly a truncation effect. The mathematics source leads chat, the closest single source, by $2.1 \pm 0.9$ points, paired over items. The lead of the mathematics source on its own domain is thus real and small.

\hi{The HumanEval scoring rule.} We grade HumanEval under two rules. The last-block rule runs only the last fenced code block of an answer against the tests, so an answer that ends with a block of tests or example calls fails even when an earlier block holds a correct solution. The every-block rule parses every fenced Python block of an answer, including a final block left unclosed. It keeps the top-level imports, function and class definitions and assignments without calls, drops tests, prints and example calls, and skips blocks that do not parse. A later definition of a function replaces an earlier one. The tests then run on the kept code, so the rule scores the code an answer contains, not the order of its blocks. The rule affects every model. The Qwen3 cold start scores 62.7 under the last-block rule and 64.3 under the every-block rule, since it too ends some answers with such a block. Table~\ref{tab:coldstart} gives 61.7 under the last-block rule from an earlier sampling run of the same model. Under the last-block rule the mathematics source loses $3.4 \pm 2.0$ points, because it ends more answers with such a block than the cold start does, while code and chat gain $0.8 \pm 2.0$ and $1.9 \pm 1.6$. Under the every-block rule the three sources change by $+1.4 \pm 1.8$, $+0.1 \pm 2.0$ and $+0.2 \pm 1.5$, and the mixture by $+0.7 \pm 1.9$. None of these is reliable. The rule matters more for Gemma 3, whose chat source ends many answers with a test block. Its gain is $15.9 \pm 2.1$ under the last-block rule and $22.8 \pm 2.2$ under the every-block rule, so code, at $+23.6 \pm 2.3$, leads chat by $10.8 \pm 2.6$ points under the last-block rule and by only $0.8 \pm 2.4$ under the every-block rule. The mathematics source changes little under either rule, $+4.6 \pm 1.7$ and $+4.2 \pm 1.8$. Every HumanEval number in the paper uses the every-block rule, except Table~\ref{tab:coldstart} and the controls of Appendix~\ref{app:panel} (Tables~\ref{tab:controls}, \ref{tab:controls_300} and \ref{tab:controls_100}), whose samples were not saved as text and keep the last-block rule. Figure~\ref{fig:head_edits} shows both rules.

\hi{An alternative explanation.} A simpler explanation does not fit the gains: generic instruction following, which would raise format compliance. The mathematics source of Qwen3, which has the largest gains, lowers format compliance by 4.0 points relative to the cold start (Table~\ref{tab:panel_qwen}), so its gain does not come with better format compliance. For Gemma 3 format compliance moves by $+0.4$ after mathematics, $-1.5$ after code and $+6.8$ after chat (Table~\ref{tab:panel_gemma}), so the check holds for the mathematics and code sources, whose gains come without a reliable rise in format compliance, and not for chat.

\section{What the Shared Gain Is Made Of}
\label{app:decoupling}

\begin{figure*}[t]
\centering
\includegraphics[width=\textwidth]{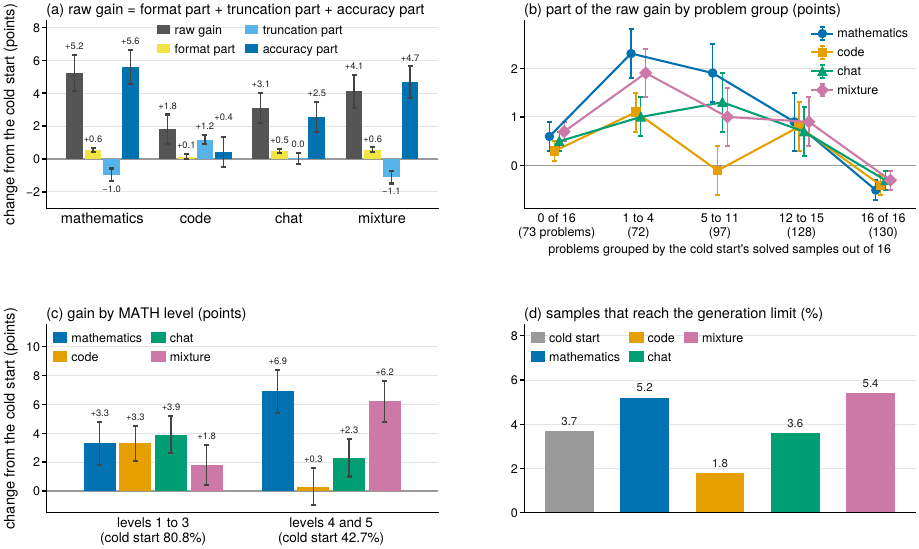}
\caption{The MATH500 gain is accuracy for the mathematics, chat and mixture sources and mostly truncation for the code source, and it falls on the problems the cold start solves in 1 to 11 of 16 samples on Qwen3, mean over the seeds of a source, paired over the 500 problems, $\pm$ SE. (a) Each source's raw gain next to its format, truncation and accuracy parts, which add up to it. (b) The part of the raw gain from each group of problems, grouped by how many of the cold start's 16 independent samples solve them, which add up to the raw gain. (c) The gain by MATH level, with the cold start's accuracy on each. (d) The share of samples that reach the generation limit of 30{,}720 tokens.}
\label{fig:gain_parts}
\end{figure*}

\begin{figure*}[t]
\centering
\includegraphics[width=\textwidth]{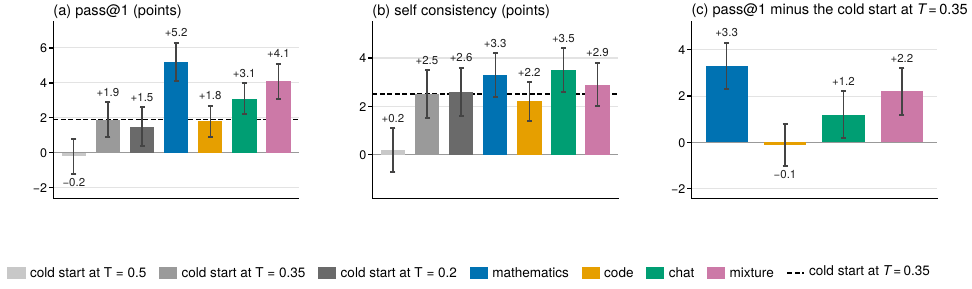}
\caption{A colder sampler makes the cold start as self-consistent as the sources but does not reproduce the pass@1 gains of mathematics and the mixture. Qwen3, paired over the 500 MATH500 problems, $\pm$ SE. (a, b) pass@1 and self-consistency. Gray: the cold start sampled at 0.5, 0.35 and 0.2, minus itself at 0.7. Colored: the sources, minus the cold start at 0.7. Dashed line: the cold start at 0.35. (c) Each source minus the cold start at 0.35, paired.}
\label{fig:sharpening}
\end{figure*}

\begin{table}[t]
\centering
\footnotesize
\setlength{\tabcolsep}{3pt}
\begin{tabular*}{\columnwidth}{@{\extracolsep{\fill}}llrrrr@{}}
\toprule
Pair & Model & Mean & Median & $>$2k & Limit \\
\midrule
\multirow{5}{*}{Qwen3} & Cold start & 1,742 & 479 & 5.8 & 3.7 \\
 & Mathematics & 2,497 & 571 & 15.2 & 5.2 \\
 & Code & 1,124 & 464 & 2.9 & 1.8 \\
 & Chat & 1,814 & 516 & 7.2 & 3.6 \\
 & Teacher & 1,381 & 540 & 9.3 & 1.6 \\
\midrule
\multirow{5}{*}{Gemma 3} & Cold start & 1,836 & 502 & 8.8 & 7.8 \\
 & Mathematics & 2,007 & 1,280 & 24.5 & 4.4 \\
 & Code & 1,402 & 401 & 8.8 & 4.9 \\
 & Chat & 924 & 543 & 2.9 & 1.8 \\
 & Teacher & 793 & 556 & 4.9 & 0.4 \\
\bottomrule
\end{tabular*}
\caption{\textbf{Response length on MATH500.} Tokens generated per response over 500 problems with four samples each at temperature 0.7: mean, median, and the percentage of responses longer than 2,048 tokens or reaching the generation limit (30,720 tokens for the Qwen3 students, 32,768 for their teacher, 16,384 for Gemma 3). Source-trained students average two training seeds.}
\label{tab:math500_length}
\end{table}

This appendix reports MATH500 response lengths for both pairs and takes apart the MATH500 gain of Sec.~\ref{sec:levels} for Qwen3. Every change is paired over items and averaged over the seeds of a source.

\hi{Response length on MATH500.} Table~\ref{tab:math500_length} gives the length of the MATH500 responses for both pairs. Mathematics training lengthens the typical response in both pairs, by about 90 tokens at the median for Qwen3 and by about 780 for Gemma 3, code training shortens it, and chat training leaves it close to the cold start. The mean is sensitive to responses that reach the generation limit, which mathematics training makes more frequent in Qwen3 and chat training makes rarer in Gemma 3.

\hi{Decomposing the gain.} Figure~\ref{fig:gain_parts}(a) splits each source's raw gain into three parts that add up to it. The format part values the change in the share of samples without a boxed answer at the cold start's accuracy among parseable answers. The truncation part does the same for samples that reach the generation limit of 30{,}720 tokens. The accuracy part is the rest. In this pair a sample that reaches the limit is a runaway generation. The mathematics source and the mixture reach the limit more often than the cold start (Figure~\ref{fig:gain_parts}(d)). Their truncation parts are therefore negative, and their accuracy parts exceed their raw gains. The code source reaches the limit less often, and its truncation part is most of its gain.

\hi{Which problems carry the gain.} Figure~\ref{fig:gain_parts}(b) sorts the problems by how many of the cold start's 16 independent samples solve them. It then reads each source's change on the source's own four samples. For mathematics, chat and the mixture, most of the gain falls on problems solved in 1 to 11 of 16 samples. For code the 5 to 11 stratum adds nothing ($-0.1 \pm 0.5$). Figure~\ref{fig:gain_parts}(c) and Figure~\ref{fig:level_bars} split the problems by MATH level. The mathematics source was trained on levels 1 to 3, and it gains more on levels 4 and 5. There it leads code by $+6.6 \pm 1.3$ points and chat by $+4.6 \pm 1.3$, paired over items. On levels 1 to 3 these leads are $-0.05 \pm 1.2$ and $-0.6 \pm 1.2$.

\hi{Is it just a sampling effect?} A lower sampling temperature makes a model more consistent, and so does every source. Each source raises self-consistency, the share of a problem's four samples that give the majority answer, by 2.2 to 3.5 points, as much as a colder cold start does (Figure~\ref{fig:sharpening}(b)). To test whether a lower temperature alone explains the gains, we also sample the cold start at 0.5, 0.35 and 0.2 instead of 0.7. Its largest pass@1 gain is $1.9 \pm 1.0$ points, at 0.35, and mathematics and the mixture gain far more (Figure~\ref{fig:sharpening}(a)). Paired against the cold start at 0.35, they still lead on pass@1 by $+3.3 \pm 1.0$ and $+2.2 \pm 1.0$, while chat leads by $+1.2 \pm 1.0$ and code not at all, neither reliably (Figure~\ref{fig:sharpening}(c)). A lower temperature thus does not account for the mathematics and mixture gains, and this test cannot tell the chat and code gains apart from a sampling effect.

\section{The Gap to the Teacher on Fixed States}
\label{app:targetkl}

\begin{figure*}[t]
\centering
\includegraphics[width=\textwidth]{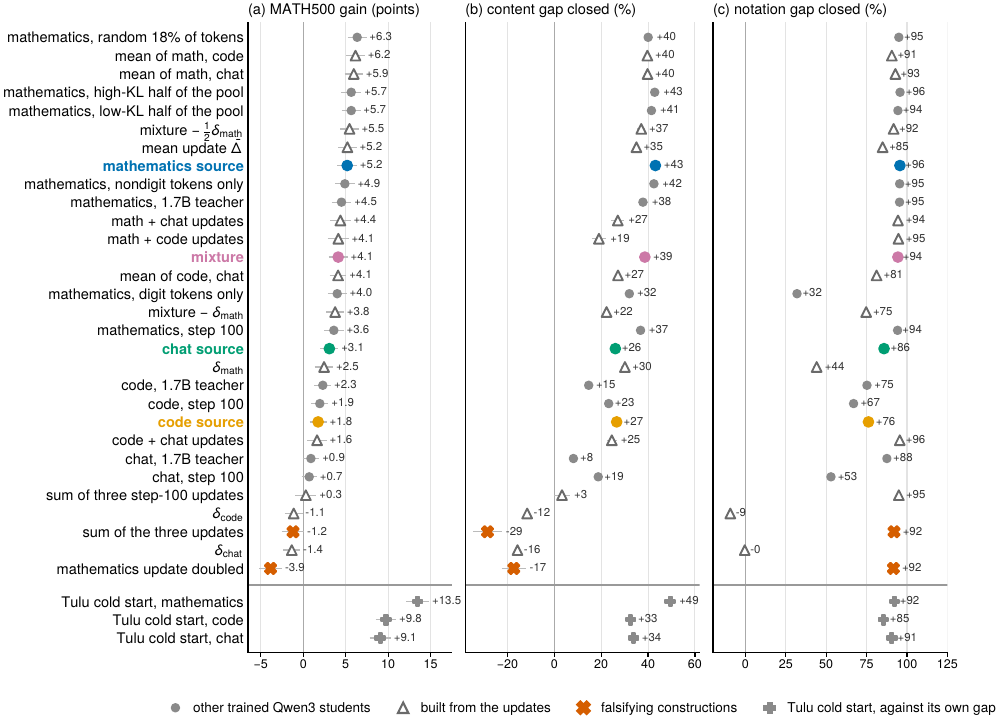}
\caption{Within Qwen3 the MATH500 gain and the share of the mathematical content gap that a model closes fall together down the rows, and the share of the notation gap does not. One row per model, seeds averaged, Qwen3 sorted by gain and the Tulu cold start's students below it against their own cold start. (a) The MATH500 gain over the model's own cold start. (b, c) The share of the cold start's gap closed on the mathematical content positions and on the notation positions. Over the 45 models of Qwen3, seeds counted separately, the rank correlation with the gain is $+0.85$ for (b) and $+0.50$ for (c). Error bars: bootstrap standard errors over problems.}
\label{fig:target_kl}
\end{figure*}

\begin{table*}[t]
\centering
\small
\setlength{\tabcolsep}{6pt}
\begin{tabular}{lccc}
\toprule
 & \multicolumn{3}{c}{closed share (\%) on the cold start's own responses to} \\
\cmidrule(lr){2-4}
Source & MATH500 & HumanEval & No Robots \\
\midrule
\multicolumn{4}{@{}l}{\textit{Qwen3}} \\
mathematics & 78.2 $\pm$ 0.4 & 2.6 $\pm$ 2.3 & 6.5 $\pm$ 0.3 \\
code & 53.2 $\pm$ 1.8 & 42.7 $\pm$ 1.4 & 7.8 $\pm$ 0.3 \\
chat & 59.6 $\pm$ 1.6 & 11.4 $\pm$ 2.0 & 12.8 $\pm$ 0.4 \\
mixture & 76.3 $\pm$ 0.6 & 40.3 $\pm$ 1.3 & 11.9 $\pm$ 0.4 \\
cold start's gap (nats per position) & 0.377 & 0.217 & 0.519 \\
responses / positions & 483 / 89{,}855 & 164 / 11{,}058 & 397 / 34{,}748 \\
\addlinespace[3pt]
\multicolumn{4}{@{}l}{\textit{Gemma 3}} \\
mathematics & 29.1 $\pm$ 0.8 & $-$1.5 $\pm$ 1.0 & 1.4 $\pm$ 0.2 \\
code & 42.5 $\pm$ 0.4 & 42.2 $\pm$ 0.6 & 3.7 $\pm$ 0.2 \\
chat & 35.2 $\pm$ 0.3 & 36.0 $\pm$ 0.5 & 20.1 $\pm$ 0.4 \\
mixture & 46.4 $\pm$ 0.5 & 42.5 $\pm$ 0.6 & 18.0 $\pm$ 0.4 \\
cold start's gap (nats per position) & 0.535 & 0.398 & 0.801 \\
responses / positions & 467 / 66{,}957 & 160 / 31{,}890 & 397 / 48{,}746 \\
\bottomrule
\end{tabular}

\caption{Share of the cold start's gap to the teacher that each trained student closes, on the cold start's own responses to three prompt sets, in both pairs. Closed share: one minus the student's summed gap over the cold start's, with both distributions in Eq.~(\ref{eq:kl}) renormalized over the teacher's 20 most likely tokens. Mean over the seeds $\pm$ a bootstrap standard error over problems. Responses use the panel's sampling settings and generation limits, unfinished responses excluded. Figure~\ref{fig:closed_grid} shows the source rows.}
\label{tab:closed_grid}
\end{table*}

\hi{Fixed-state evaluation.} We evaluate every model on the same token sequences: the cold start's own MATH500 responses, one per problem at the standard sampling settings. Of the 500 responses, 483 finish before the generation limit, which yields 89{,}855 token positions. At each position we compute the divergence of Eq.~(\ref{eq:kl}) between the teacher's and the model's next-token distributions, each renormalized over the teacher's 20 most likely tokens. The cold start's gap averages 0.377 nats per position. We report a closed share, one minus the model's summed gap divided by the cold start's summed gap: 100\% means the model matches the teacher, and a negative value means it moved away. Standard errors come from a bootstrap over problems. We compute the share over all positions and over two subsets. We define the mathematical content positions as those holding a digit, an operator or a single-letter variable (28\% of the positions, 4.4\% of the gap), and the notation positions as the 1.3\% where the cold start opens mathematics with \texttt{\textbackslash(} or \texttt{\textbackslash[} and the teacher writes \texttt{\$} (31.5\% of the gap).

\hi{Models.} Figure~\ref{fig:target_kl} shows 45 models of Qwen3, seeds counted separately: the three sources (two seeds each) and the mixture (three), the 13 constructions built from their updates (Appendix~\ref{app:constructs}) with a second seed where one exists and the two edited mixtures, and in gray 14 further trained variants (step-100 checkpoints, restricted-KL and pool-split variants of the mathematics source, and the sources under the 1.7B teacher). Two constructions are marked as falsifiers, the sum of the three updates and the doubled mathematics update, because they lose MATH500 and so test whether the content share falls with the gain. The Tulu cold start's students are shown below, with their share taken against its own cold start's gap to the same teacher.

\hi{From one cold start.} Within Qwen3, models that close more of the mathematical content gap gain more on MATH500 (Figure~\ref{fig:target_kl}). The Spearman correlation is $+0.85$ on the mathematical content ($n = 45$, permutation $p < 0.0002$) and only $+0.50$ on the notation positions: every trained model closes 32 to 96\% of the notation gap, largely regardless of its MATH500 gain. The constructions and the step-100 checkpoints are derived from the trained sources, so the 45 models are not independent. Restricted to the 20 independently trained models, the correlation is $+0.86$ on the mathematical content (permutation $p < 0.0001$) and $+0.67$ on the notation positions. The two falsifying constructions test whether matching the teacher's notation alone brings the gain, since they are built from the updates to overshoot it: both close 92\% of the notation gap but widen the mathematical content gap, and both have negative MATH500 changes. Matching the teacher's notation is thus not enough to recover its mathematical content or the gain.

\hi{Across cold starts.} The association from one cold start does not imply a common relationship across cold starts. The Tulu cold start's students gain $+9.1$ to $+13.5$ points while closing 33 to 49\% of its mathematical content gap, and its code source closes less of that gap than the mathematics source of Qwen3 (33 against 43\%) yet gains more ($+9.8$ against $+5.2$ points). Each share is taken against its own cold start's gap, so the shares of two cold starts do not lie on one scale.

\hi{Other domains and Gemma 3.} The same measurement on the cold start's responses to the 164 HumanEval prompts and the 422 No Robots test prompts that pass the cold-start filter of Appendix~\ref{app:datasets}, and on all three prompt sets for Gemma 3, gives Table~\ref{tab:closed_grid} and Figure~\ref{fig:closed_grid}, which Sec.~\ref{sec:levels} reads. Two points of Qwen3 are not visible there: the mathematics source on the HumanEval states is the only estimate within two standard errors of zero, and the trained mixture closes about as much of each gap as the best single source and never reliably more. For Gemma 3 the cold start's gap is 0.535, 0.398 and 0.801 nats per position. The mixture matches the best single source on the HumanEval states, comes within 2.1 points of it on the chat states and exceeds every source on the MATH500 states (46 against 43\%), whereas the mathematics source closes the least of the MATH500 gap. All three Gemma sources raise their entropy on the cold start's states, and much of the mathematics source's shortfall comes from markdown bold tokens. Without these positions it closes 34\% of the gap against 42 after code, so the ordering stands. The mathematical content positions hold 15\% of the Gemma 3 cold start's MATH500 gap, against 4.4\% in Qwen3. On the Qwen3 HumanEval states, the text outside the code block holds 23\% of the positions but 69\% of the cold start's gap. The code source closes $55.8 \pm 1.1$\% of that part but only $14.3 \pm 1.8$\% of the gap on newly written code lines, so 90\% of its reduction comes from outside the code. Mathematics and chat close $5.0 \pm 1.6$ and $8.2 \pm 1.2$\% on the new code lines.

\section{The Weight Decomposition in Full}
\label{app:constructs}

\begin{figure*}[t]
\centering
\includegraphics[width=\textwidth]{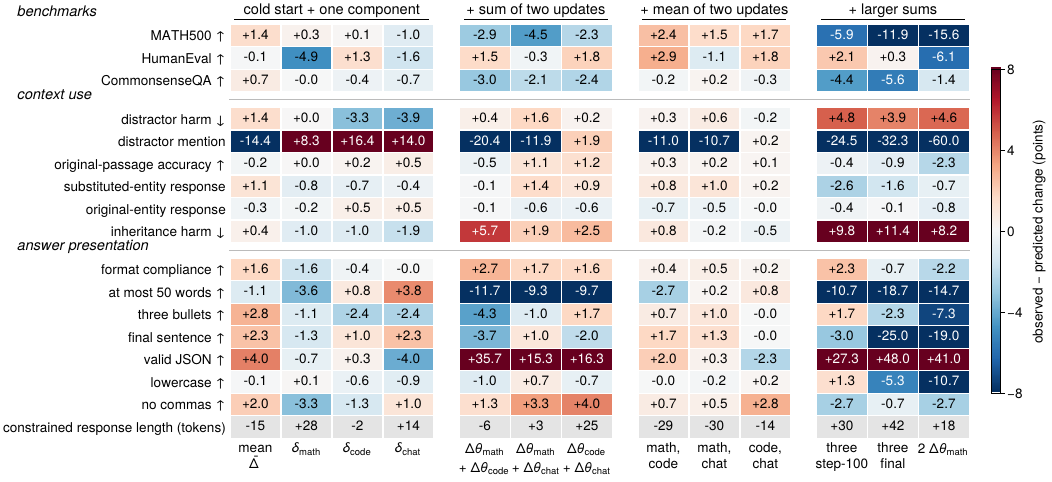}
\caption{Single components and most sums of two updates stay within a few points of the additive prediction, while the larger sums do not, and the valid JSON row breaks for every sum of two (Qwen3, first seed). Each cell: the observed minus the predicted change in points, as number and as color, clipped at $\pm 8$, red above the prediction, the tokens row in gray. Columns: the 13 constructions in four groups, each added to the cold start. Gaps, the mean absolute residual over the 16 percentage-point rows: 2.1, 1.7, 1.9 and 2.4 for the single components, 5.9, 3.6 and 3.1 for the sums of two, 1.7, 1.2 and 0.7 for the means of two, and 6.5, 10.5 and 12.3 for the larger sums. The observed and predicted values of the four single components and the three sums of two are in Figure~\ref{fig:constructs_scatter}.}
\label{fig:constructs_heat}
\end{figure*}

\begin{figure*}[t]
\centering
\includegraphics[width=\textwidth]{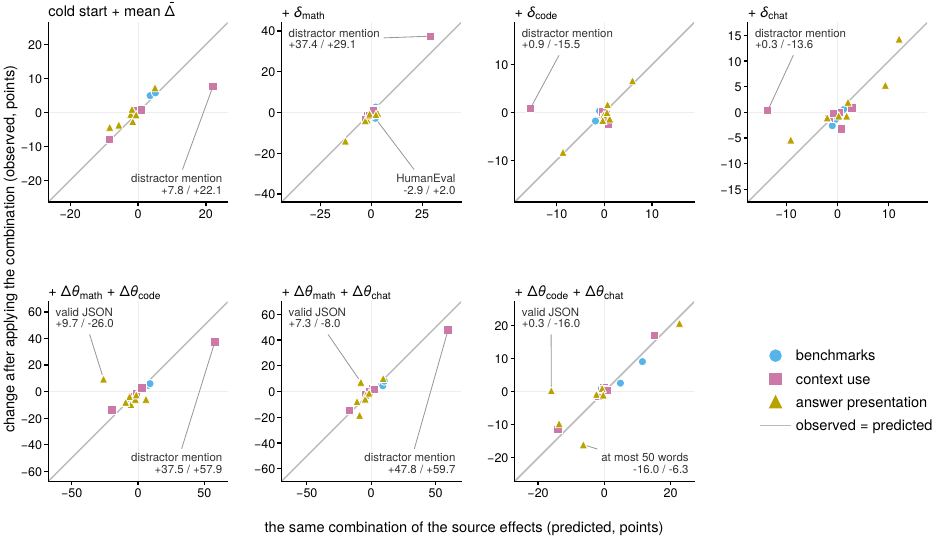}
\caption{The single components lie on the additive diagonal on nearly every behavior, and the sums of two updates depart from it on the format constraints and on distractor mention while staying close to it elsewhere (Qwen3, first seed). One panel per construction added to the cold start, one point per percentage-point behavior, 16 in each panel, colored by block. The diagonal is the change predicted from the single-source effects. The two points farthest from the diagonal in each panel are named, with their observed / predicted change, when they are more than 4 points off it.}
\label{fig:constructs_scatter}
\end{figure*}

\begin{figure}[t]
\centering
\includegraphics[width=\columnwidth]{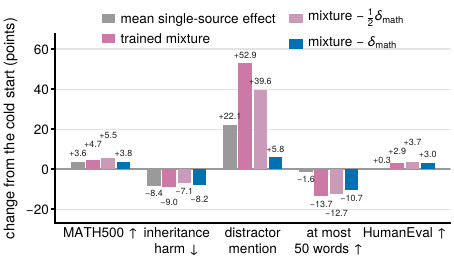}
\caption{Subtracting the mathematics component from the trained mixture removes its fingerprint and keeps its shared changes (Qwen3, first seed, changes from the cold start). Bars: the mean of the three single-source effects, the trained mixture, and the mixture with half or all of $\delta_{\mathrm{math}}$ subtracted without training, on the behaviors the text reads.}
\label{fig:mixture_edit}
\end{figure}

\begin{figure}[t]
\centering
\includegraphics[width=\columnwidth]{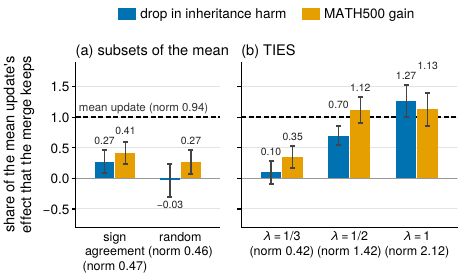}
\caption{Only merges whose norm reaches the mean update's keep the shared changes (Qwen3, first seed). Bars: the share of the mean update's effect that a merge keeps, on the drop in inheritance harm and on the MATH500 gain, $\pm$ a paired item bootstrap standard error. (a) The mean update kept only on the weights where the three updates agree in sign, against a random subset of the same count and norm. (b) TIES at three scales, with the norm of the merged update under each.}
\label{fig:merges}
\end{figure}

\hi{The gap and its floor.} A built model is compared, behavior by behavior, with the change that the first seed's single-source effects predict under additivity. Its gap is the mean absolute difference between observed and predicted change over the 16 percentage-point behaviors, every row but constrained response length. The seed floor, the gap between a construction from the first seed and the same construction rebuilt from the second seed's weights, is 0.8 to 2.3 points, so gaps of that size are within training noise. The gap is an aggregate, and a model with a small gap can still miss a single row by much more.

\hi{Which constructions stay near the prediction.} The mean update and the three source-specific components have gaps of 1.7 to 2.4 points, and the three means of two final updates, the mean update built without the third source, have gaps of 0.7 to 1.7, all within or close to the seed floor (Figure~\ref{fig:constructs_heat}). The three sums of two updates have gaps of 3.6 for mathematics and chat, 3.1 for code and chat and 5.9 for mathematics and code. All three depart from the prediction on valid JSON, most of all the mathematics and code sum: its observed change is $+9.7$ points, against a predicted $-26.0$ (Figure~\ref{fig:constructs_scatter}). The three larger constructions, the sum of the three step-100 updates, the sum of the three final updates and the doubled mathematics update, have gaps of 6.5, 10.5 and 12.3, several times the floor. Their largest departures from the prediction are on MATH500 and the format constraints: the predicted MATH500 gains are largely absent, and the format behaviors shift well away from their predicted values.

The sum of all three final updates lowers inheritance harm by 14 points, beyond any single source, but MATH500 falls by about a point instead of gaining the predicted 11 (Figure~\ref{fig:constructs_heat}). The two shared changes therefore respond differently to the same combination of updates.

\hi{The trained mixture.} A data mixture of the three pools comes within 1.1 points of the best source on MATH500 for Qwen3 and stays 3.8 points below it for Gemma 3 (Tables~\ref{tab:panel_qwen} and \ref{tab:panel_gemma}). Figure~\ref{fig:mixture_edit} shows the residual-subtraction intervention for Qwen. The trained mixture exceeds the mean single-source effect on MATH500 and carries a mathematics fingerprint as large as the mathematics source's own. Subtracting $\delta_{\mathrm{math}}$ without further training reduces its distractor-mention effect from $+53$ to $+6$ points and its MATH500 gain from $+4.7$ to $+3.8$ (first seed). Both MATH500 and inheritance harm stay within a point of the mixture's values, and subtracting half of the component produces about a quarter of the full fingerprint reduction. Measured against the mixture minus the linear prediction of the subtracted part, the two edits have gaps of 1.2 and 3.5 points, and the full subtraction departs from the linear prediction most on the fingerprint row itself.

\hi{Merges.} A merge by sign agreement~\citep{ties,usa} keeps the weights on which the three updates agree, and it could isolate the shared part if that part sat on these weights. All three final updates move about 12\% of the weights, and on 40\% of those they agree in sign, 4.7\% of all weights, against 39.5\% for three Gaussian directions with the same pairwise cosine similarities, which suggests little sign-agreement structure beyond what the cosine similarities predict. Figure~\ref{fig:merges} shows the two comparisons. The mean update kept only on the sign-agreeing weights retains no more of the two shared changes than a random subset of the mean's support with the same count and norm, and their paired difference is within noise on both. Retention follows the norm of the merged update instead. TIES~\citep{ties} keeps the largest 20\% of each update's entries, elects one sign per weight from the trimmed sum, averages the entries that carry that sign, and scales the result by a factor $\lambda$. It retains the shared changes only when its merged update has a norm at least as large as the mean update's, at $\lambda = 1/2$ and $\lambda = 1$. At $\lambda = 1/3$ the merged update has less than half of the mean's norm, and most of the shared changes are lost. These results provide no evidence that the shared changes are concentrated on the sign-agreeing weights.

\section{Error Inheritance in Full}
\label{app:inheritance}

\begin{figure*}[t]
\centering
\includegraphics[width=\textwidth]{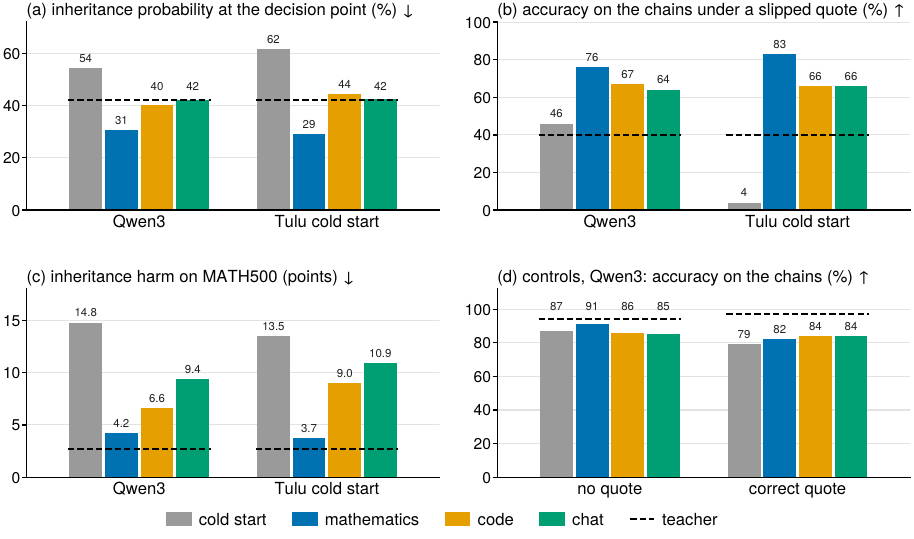}
\caption{From each of the two cold starts, every source lowers the inheritance probability and raises the accuracy under a slipped quote, and every source but chat from the Tulu cold start reliably lowers the inheritance harm. Bars: the cold start and the three sources of each group, dashed line: the teacher, which is Qwen3-8B for Qwen3 and the Tulu cold start. (a) Probability of the quoted wrong value at the decision point of the synthetic chains. (b) Free generation accuracy on the chains under a slipped quote, where the Tulu cold start's bar is low because almost half of its samples end without a final answer. (c) Inheritance harm on MATH500. (d) The two Qwen controls, accuracy on the chains with no quoted attempt and with a correct one. The inheritance probability and free generation use the first seed, the harm averages two seeds.}
\label{fig:inheritance}
\end{figure*}

Secs.~\ref{sec:read} and \ref{sec:locate} examine \errinh from three angles, which Figure~\ref{fig:inheritance} sets side by side for each of the two cold starts. The inheritance probability measures the probability of the quoted wrong value at the decision point of the synthetic chains. Free generation measures the final-answer accuracy when the model continues from a slipped quote on those chains. The MATH500 harm is the inheritance harm of the behavior panel, a different task and a different measurement. From each of the two cold starts, every source lowers the inheritance probability and raises the accuracy under a slipped quote, and every source lowers the harm, reliably except chat from the Tulu cold start.

\hi{The chains and the quoted attempts.} A synthetic chain starts from an integer between 12 and 99 and applies a sequence of integer operations in order, each written as one step with its result. The quoted attempt is the first half of the correct steps with the last shown value replaced by a plausible wrong one, posed in the user turn as a previous attempt to complete. The forced prefix restates the correct steps up to the slipped one and begins that step, and the inheritance probability is the probability of the wrong token at the first token where the two values differ, with the same prefix under the plain problem as control. Reported inheritance probabilities are means over the chains. The MATH500 quoted attempts are built in the same way from the Qwen3-8B teacher's own nonthinking solutions. For the 414 problems that the teacher solves with at least four lines before the final answer, the correct quote is the first half of those lines and the slipped quote is the same block with its last standalone number perturbed.

\hi{Controls.} Two controls for Qwen3 show that these changes do not come from losing arithmetic ability or from becoming insensitive to quoted attempts. Without a quote, accuracy on the chains stays at 85 to 91\% for every source, against 87\% for the cold start. Under a correct quoted attempt, accuracy rises from 79\% for the cold start to 82 to 84\% (Figure~\ref{fig:inheritance}(d)).

\hi{Reference points.} The raw Qwen3-1.7B-Base has an inheritance probability of 64\%, and the cold start itself lowers it to 54.3\%. The teacher's inheritance probability is not a target for the students, because the inheritance probability forces the teacher through a quoted attempt that it would not write itself. Free generation is a different matter: under a slipped quote the teacher is right only 40\% of the time, against 46\% for the cold start, because it continues from the quoted line. When the wrong value stands in the model's own prefix instead of a quoted attempt, no model recovers: on the same chains the cold start, the three sources and the nonthinking teacher reach the right answer on at most 0.1\% of the samples.

\hi{The Tulu cold start.} From the cold start written by Tulu-3-8B instead of the teacher, every source ends within 2.5 points of the inheritance harm that the same source reaches from the teacher-written cold start of Qwen3. The chat source also gains 9.1 points on MATH500 while its change in harm is within noise. Almost half of the Tulu cold start's samples under a slipped quote end without a final answer, against almost none for the teacher-written cold start, so its free generation accuracy is not comparable with the other lines.

\section{Copy Heads: Ablation, Transplants and Steering}
\label{app:heads}

\begin{figure}[t]
\centering
\includegraphics[width=\columnwidth]{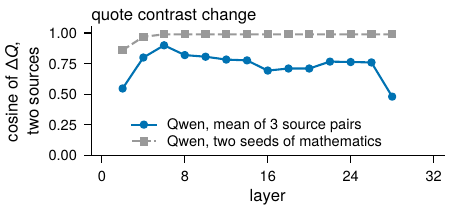}
\caption{Cosine between the changes $\Delta Q$ of the quote contrast (Eq.~(\ref{eq:dd})) of two sources, by LLM layer. Curves: the mean over the three source pairs of the Qwen student and two seeds of the mathematics source (the ceiling). Random directions give 0. Layer 0 (the embedding), where the contrast is zero, is omitted.}
\label{fig:mech_repr}
\end{figure}

\begin{figure*}[t]
\centering
\includegraphics[width=\textwidth]{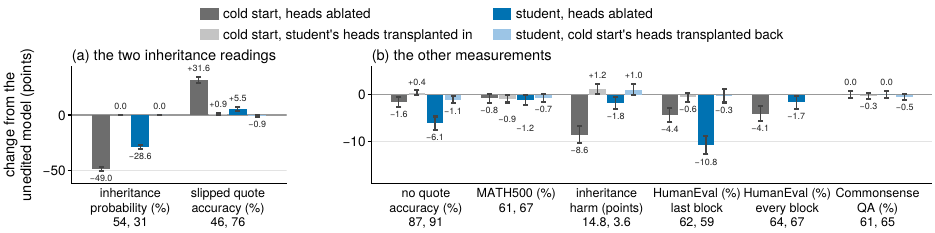}
\caption{Editing the three copy heads without training (Qwen3, first seed of the mathematics student). Bars: change from the unedited model, $\pm$ item standard error, with the three heads mean-ablated or the other model's heads transplanted in. Tick labels: unedited levels (cold start, student). (a) The inheritance probability and the accuracy under a slipped quote. (b) The other measurements.}
\label{fig:head_edits}
\end{figure*}

This appendix gives the evidence behind Sec.~\ref{sec:rq3}, from the agreement of the sources in the representation to the head edits and the cross-source comparison of the heads, and finally to steering and a direction reset. Figure~\ref{fig:mech_repr} asks whether the sources change the quote contrast in the same direction. Figures~\ref{fig:head_edits} and \ref{fig:mechanism} ask whether a few heads carry the copying and what else these heads do. The per-head changes ask whether the sources change the same heads. Steering and a direction reset ask whether moving along one direction moves the behavior and how much of the sources' change lies along it.

\hi{Quote contrast.} For the representation comparison of Sec.~\ref{sec:locate}, we define the quote contrast as the hidden state at the decision point under the slipped quote minus that under the plain problem, and compare it before and after training:
\begin{equation}
\begin{aligned}
Q(\theta)&=h_\theta(\mathrm{slip})-h_\theta(\mathrm{orig}),\\
\Delta Q_s&=Q(\theta_s)-Q(\theta_0),
\end{aligned}
\label{eq:dd}
\end{equation}
where $h_\theta$ is the hidden state in a given layer under the slipped quote ($\mathrm{slip}$) or the plain problem ($\mathrm{orig}$). The difference of two changes removes the shift that training gives every text, with or without a quote, and we compare $\Delta Q_s$ across sources by cosine.

\hi{The same direction in the representation.} Figure~\ref{fig:mech_repr} gives the cosine between two sources' changes $\Delta Q$ of the quote contrast (Eq.~(\ref{eq:dd})) at each layer. Every cosine here is taken after each dimension of the residual stream is standardized by the cold start's spread over the chains. For Qwen3 the three source pairs agree at 0.70 to 0.95 from layer 6 to layer 14 and at 0.58 to 0.87 from layers 16 to 26, against 0.92 to 0.99 between two seeds of one source from layer 6 on and 0 for random directions. The final layer drops to 0.30 to 0.62 between sources while the seeds stay above 0.9. The per-item cosine similarities, taken chain by chain in the same space and then averaged, show no comparable drop: they stand at 0.64 to 0.77 between sources at the final layer against 0.74 to 0.84 at layer 6, which suggests that the sharp drop of the aggregate cosine comes largely from the final normalization rather than from a comparable loss of agreement between the sources. The sources thus change the quote contrast in substantially aligned directions through most of the network.

\hi{Head ablation and transplants.} We identify copy heads functionally: we mean-ablate each of the 448 heads of the cold start one at a time on the 200 slip chains and rank them by the drop in the inheritance probability, not by their attention patterns. The three strongest are L21H8, L27H6 and L15H11, with drops of 26, 21 and 20 points alone, and Figure~\ref{fig:mechanism} adds the next seven in the same order. The inheritance probability and the chain accuracies of the edited models are read on the same 200 chains that selected the heads, so they are not an out-of-sample test of the three heads. The inheritance harm is read on the 414 MATH500 problems, and MATH500, HumanEval and CommonsenseQA on their own items. Mean ablation replaces a head's output at every position by its mean over the 75{,}284 tokens of the chain texts, computed on the unedited model. A transplant copies a head's query, key, value and output weights from the donor model. Edited and unedited models are separate generations, so every paired standard error includes sampling noise. Figure~\ref{fig:head_edits} gives every measurement. Ablating the three heads takes the inheritance probability from 54 to 5\% in the cold start, from 31 to 2\% in the mathematics student, and from 40 and 42\% to 3 and 4\% in the code and chat students, and raises the accuracy under a slipped quote by 32, 6, 1 and 5 points. Table~\ref{tab:head_edit} gives the inheritance harm and MATH500 changes of all four models. The two transplants, the cold start carrying the student's three heads and the student carrying the cold start's, leave every measured outcome within noise of the unedited model, consistent with how little training changed these heads: 0.1 to 0.2\% of each head's own weight norm.

\hi{Side effects.} The heads that carry the copying also carry the model's own intermediate values. Ablating them costs the mathematics student $6.1 \pm 1.4$ points on the chains without a quoted attempt, through carry errors such as 3087 for 2987, and costs the cold start $4.4 \pm 1.5$ points on HumanEval under the last-block rule and $4.1 \pm 1.6$ under the every-block rule. The student's larger HumanEval loss under the last-block rule ($-10.8 \pm 2.0$) is mostly format, since the ablated student ends more answers with a block of example calls and the every-block rule gives $-1.7 \pm 1.4$. Neither model shows a detectable change on MATH500 or CommonsenseQA. After ablation, the mathematics student remains $4.6 \pm 1.2$ points above the unedited cold start on MATH500. The three heads therefore contribute both to copying the quoted value and to carrying the model's own intermediate values.

\hi{The same heads in every source.} For each of the 448 heads we take the change under a source in its direct contribution to the wrong-minus-right logit at the decision point (Sec.~\ref{sec:locate}). These per-head changes agree between sources at a cosine of 0.95 to 0.98, and between seeds at 1.00 to two decimals: all three sources reduce the direct contributions of the copy heads and raise those of the same copy-suppressing heads. The agreement does not rest on the largest heads alone. For the mathematics source the ten largest heads carry 99\% of the squared norm of its change, and without them the sources still agree at 0.72 to 0.92, against 0.04 for the 95th percentile of a permutation null. The sources show no sign of a separate head-level route: each one reduces the contributions of the heads that the others reduce.

\begin{figure}[t]
\centering
\includegraphics[width=\columnwidth]{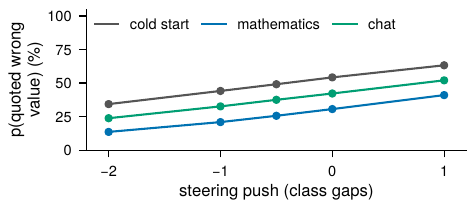}
\caption{\textbf{Error inheritance under representation steering.} Inheritance probability in the Qwen3 cold start and mathematics- and chat-trained students when steering along the cold start's copy direction at layer 20. The horizontal axis is in class-gap units; negative values steer toward recomputing.}
\label{fig:steering}
\end{figure}

\hi{Steering and a direction reset.} The two interventions answer different questions. Steering asks whether moving along one direction moves the behavior, and the reset asks how much of a source's change lies along it. The direction is taken on the cold start as the difference between two mean quote contrasts, over the texts in which the model copies the wrong value and over those in which it recomputes. This difference has by construction the length of one class gap, the distance between the two class means. Steering adds multiples of this direction to the residual stream at the decision position. At layer 20, one class gap toward recomputing takes the cold start's inheritance probability from 54.2 to 44.1\%, and one gap the other way takes it to 63.2\% (Figure~\ref{fig:steering}). On the unquoted chain the model keeps the right value with probability 98.7 to 98.9\%, and free generation under a slipped quote moves with the inheritance probability. Free generation in the steering runs uses two samples per chain. The reset sets a source's component along the direction back to the cold start's value. At layer 20 it restores 9 to 11\% of the drop in the inheritance probability that the source produced, less at other layers, against at most 3\% for random and orthogonal directions. Moving along the direction thus moves the behavior, but only a small fraction of the change that training produced lies along it.

\end{document}